\documentclass[10pt,twocolumn,letterpaper]{article}
\usepackage[table,dvipsnames, svgnames]{xcolor}   %
\usepackage[pagenumbers]{cvpr} %

\usepackage{amsmath,amsfonts,bm}

\def\eqref#1{equation~\ref{#1}}

\def\1{\bm{1}}

\DeclareMathAlphabet{\mathsfit}{\encodingdefault}{\sfdefault}{m}{sl}
\SetMathAlphabet{\mathsfit}{bold}{\encodingdefault}{\sfdefault}{bx}{n}

\definecolor{cvprblue}{rgb}{0.21,0.49,0.74}
\usepackage[breaklinks,colorlinks,allcolors=cvprblue]{hyperref}
\usepackage{url}
\hypersetup{
  pdftitle={Divide and Accelerate: Exploiting Source--Target Asymmetry for Efficient Video Editing},
  pdfauthor={Hao Phung, Matan Levy, Kfir Aberman, Hadar Averbuch-Elor}
}

\usepackage[utf8]{inputenc} %
\usepackage[T1]{fontenc}    %
\usepackage{booktabs}       %
\usepackage{amsfonts}       %
\usepackage{nicefrac}       %
\usepackage{microtype}      %
\usepackage{graphicx}
\usepackage{float}
\usepackage{algorithm}
\usepackage{algpseudocode}
\usepackage{amsmath}
\usepackage{multirow}
\usepackage{tikz}
\usepackage{pgfplots}
\pgfplotsset{compat=1.18}
\usepackage{soul}
\usepackage[normalem]{ulem}
\usepackage{makecell}

\newcommand{\ignorethis}[1]{}

\definecolor{accRed}{HTML}{ED1B2F}
\definecolor{accOrange}{HTML}{FF6A00}
\definecolor{accYellow}{HTML}{FFC400}
\definecolor{accLightGreen}{HTML}{8CC63F}
\definecolor{accGreen}{HTML}{00A651}

\definecolor{divideGray}{HTML}{7A7A7A}

\newcommand{\methodname}{DnA}

\newcommand{\arxivtext}[2]{#2}

\usepackage{graphicx}
\usepackage{wrapfig}
\usepackage[dvipsnames, svgnames]{xcolor}
\usepackage{tabularx} %
\newcommand{\cc}[1]{{\color{purple}#1}}

\usepackage{xspace}

\makeatletter
\@ifundefined{onedot}{%
\DeclareRobustCommand\onedot{\futurelet\@let@token\@onedot}
\def\@onedot{\ifx\@let@token.\else.\null\fi\xspace}

}{}
\makeatother

\renewcommand{\arxivtext}[2]{#1}

\newcommand{\ReCoCrossStepTargetSource}{15.25}

\newcommand{\ReCoWithinStepTargetSource}{2.69}

\newcommand{\VideoCoFCrossStepTargetSource}{2.96}

\newcommand{\VideoCoFWithinStepTargetSource}{1.58}

\newcommand{\BerniniCrossStepTargetSource}{2.37}

\newcommand{\BerniniWithinStepTargetSource}{5.57}

\title{
\raisebox{-0.30\height}{%
    \includegraphics[height=1.8em]{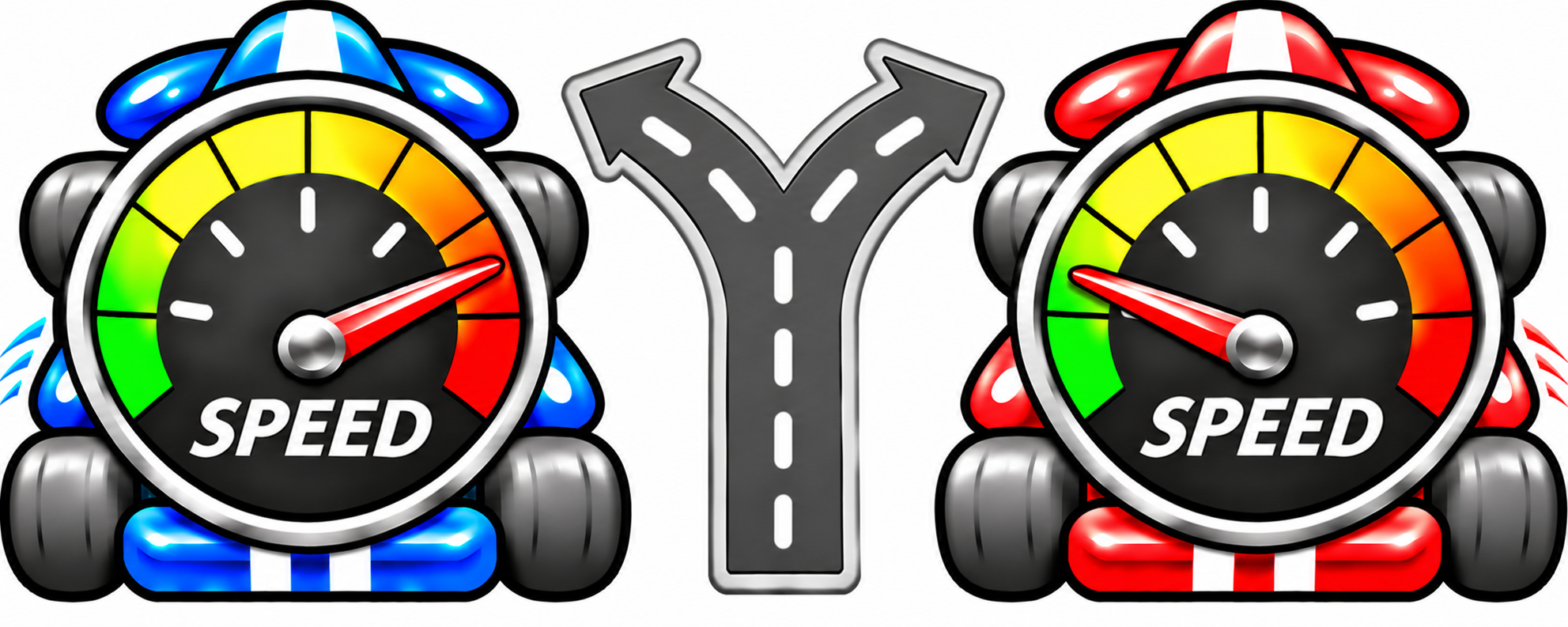}%
}%
\hspace{0.35em}%
Divide and Accelerate:
\\
Exploiting \textcolor{blue}{Source}--\textcolor{BrickRed}{Target} Asymmetry for Efficient Video Editing
}

\author{%
  Hao Phung$^{1}$\thanks{Correspondence: \href{mailto:htp26@cornell.edu}{\texttt{htp26@cornell.edu}}} \quad
  Matan Levy$^{1}$ \quad
  Kfir Aberman$^{2}$ \quad
  Hadar Averbuch-Elor$^{1}$ \\[0.5em]
  $^{1}$Cornell University \qquad
  $^{2}$Decart \\[0.35em]
  {\normalsize Project page: \url{https://cornell-vailab.github.io/DnA/}}
}

\begin{document}

\makeatletter
\g@addto@macro\@maketitle{%
  \begin{minipage}{\textwidth}
    \centering
    \captionsetup{type=figure}
    \includegraphics[width=\textwidth]{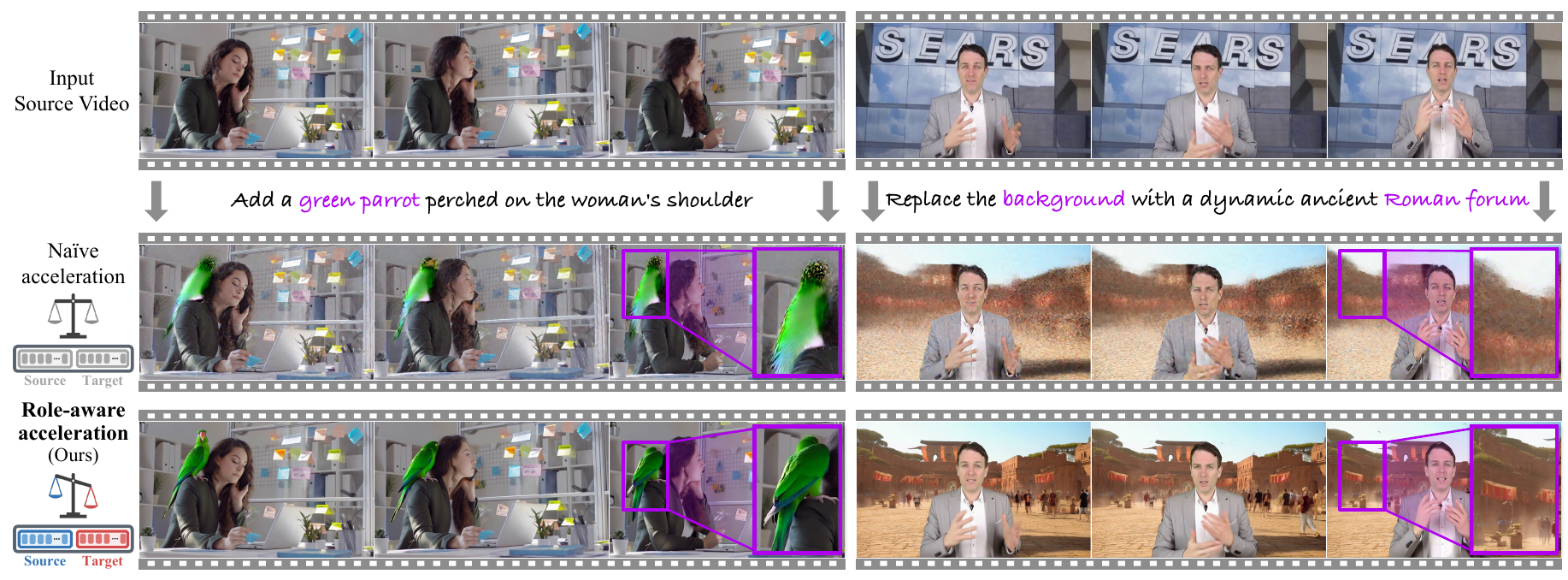}
    \vspace{-10pt}
    \caption{
    Given an input source video and an editing instruction, our method accelerates the underlying video editor by exploiting the asymmetric redundancy of \textcolor{blue}{source tokens}, which originate from the source video, and \textcolor{BrickRed}{target tokens}, which progressively evolve toward the target edited video. As demonstrated above, our role-aware approach preserves sharp structural details and edit fidelity at approximately $5\times$ acceleration, while the role-agnostic baseline exhibits severe ghosting and visual artifacts.
    }
    \label{fig:Teaser}
  \end{minipage}
  \vspace{12pt}
}
\makeatother
\maketitle

\addtocontents{toc}{\protect\setcounter{tocdepth}{0}}
\begin{abstract}
Modern video editing models are typically built upon pretrained video generation models, inheriting their substantial computational demands while introducing additional overhead to process the source video. This creates a paradoxical compute regime: editing requires additional computation to process the source video, even though source tokens encode content that is given and need not be synthesized from scratch.
In this work, we uncover a consistent computational asymmetry between the source and target tokens, finding that source features are more redundant than target features across both denoising steps and neighboring frames. Motivated by this observation, we introduce \methodname{}, a training-free, role-aware acceleration framework that independently optimizes feature caching and temporal token reduction for source and target tokens under a given compute budget. Across diverse video editors, editing tasks, and acceleration methods, our approach consistently improves the quality–compute trade-off, preserving visual fidelity even at aggressive acceleration rates of up to $10\times$ in FLOPs.
\end{abstract}

\section{Introduction}
\label{sec:intro}
Modern video editors build upon powerful pretrained text-to-video generation models, enabling remarkable editing capabilities while also inheriting their substantial computational cost. Editing further incurs the cost of processing the source video, making it typically more computationally expensive than generation. Paradoxically, editing starts with substantially more information: the source already specifies much of the desired appearance, structure, and motion. 
This mismatch between the information already available and the computation required presents a compelling opportunity to eliminate redundant computation and accelerate editing.

Because editors share their architecture with generators, existing acceleration techniques, such as feature caching \cite{zhou2025easycache,liu2025timestep,bu2026dicache,ma2026magcache} and token reduction ~\cite{bolya2023token,sun2025asymrnr}, can be readily applied to editing. But these methods were largely designed for generation and overlook a fundamental distinction: editing involves source video tokens, which provide the conditioning information, in addition to the target tokens, which progressively evolve toward the output. Despite their different roles, conventional acceleration methods apply homogeneous policies to both. It raises the question: should we really treat source and target tokens equally? 

We investigate whether these different semantic roles translate into different computational behavior. Across three editors with different architectures ~\cite{yang2025videocof,bernini,zhang2026incontext}, we discover a consistent asymmetry: source features exhibit substantially less variation than target features, both across denoising steps and across neighboring video frames. This empirical observation suggests that source conditioning can tolerate more aggressive computation reuse and token reduction, while target synthesis requires greater computational capacity.

Motivated by this asymmetry, we introduce \emph{Divide and Accelerate} (\methodname{}), a training-free, role-aware acceleration framework that decouples the computation allocated to source and target tokens. Instead of treating all tokens equally, we independently control caching across denoising steps and temporal token reduction within each step, for each token role. A budget-aware policy search determines how to divide computation between the two roles to maximize editing quality under a given computational budget.

We demonstrate that role-aware acceleration consistently improves the quality–compute trade-off across different editing architectures, tasks, and caching methods. These gains become particularly pronounced under aggressive acceleration. As illustrated in \Cref{fig:Teaser}, at approximately $5\times$ speedup ($\nicefrac{1}{5}$ FLOPs), our approach better preserves visual quality and edit fidelity, while conventional role-agnostic acceleration introduces visible artifacts, including ghosting and blur. These results highlight the importance of allocating computation according to the distinct roles of source and target tokens. 

Explicitly stated, our contributions are:\footnote{Code and acceleration policies will be released upon acceptance.}
\begin{itemize}
\item \textbf{Asymmetric computational dynamics in video editing}. We reveal distinct and consistent source and target feature dynamics across denoising steps and video frames. %

\item \textbf{Training-free, role-aware acceleration}. We introduce \methodname{}, combining independent source and target caching and token reduction with budget-aware policy search.

\item \textbf{Improved quality--compute trade-offs}. We show consistent gains across editing architectures, tasks, and caching methods, particularly under aggressive acceleration.
\end{itemize}

\section{Related Work}
\label{sec:rw}

\paragraph{Video Editing Models.}
Video editing methods build on pretrained generative models through either training-free adaptation or task-specific training. Training-free editors preserve temporal consistency by reusing source attention maps~\cite{qi2023fatezero}, propagating diffusion features through inter-frame correspondences~\cite{geyer2024tokenflow}, or conditioning image-to-video generation on an edited frame~\cite{ku2024anyvv,cohen2024slicedit}.
Training-based editors instead learn to generate edited videos conditioned on a source video and an edit instruction. Several work process source and target tokens jointly in a diffusion backbone~\cite{bai2026scaling,bernini,yang2025videocof} while others encode the source in a separate conditioning branch~\cite{zhang2026incontext}. As naturally stronger performers compared to training-free ones, we study trained editors from both families to identify acceleration opportunities across architectures based on the semantic roles of source conditioning and target synthesis.

\paragraph{Acceleration for Video Models.}

Diffusion acceleration strategies were mostly introduced to Video Generation models, and generally fall into two paradigms: \emph{training-based} approaches, including few-step distillation~\cite{yin2025slow,pika2026flex}, learned sparse attention~\cite{xi2025sparse}, post-training quantization~\cite{zhao2024vidit,li2024svdquant}; and \emph{training-free} approaches, such as feature caching~\cite{liu2025timestep,lyu2025fastercache} and token reduction~\cite{bolya2023token,sun2025asymrnr}. In this work, we focus on such training-free techniques, which enable plug-and-play acceleration for pretrained video editors, sidestepping costly weight updates while preserving the base model's editing priors. %

\emph{Feature caching} reuses output features across denoising steps, bypassing specific steps' computation by using cached features. Adaptive approaches trigger cache reuse online during inference, based on internal feature comparisons and a predefined decision threshold~\cite{liu2025timestep,zhou2025easycache,bu2026dicache,haghighi2026sencache,kahatapitiya2025adaptive}, whereas schedule-based methods determine reuse decisions offline before inference, based on a schedule defined by constant time intervals or calibrated sample feature statistics~\cite{zhao2025real,ma2026magcache}

\emph{Token reduction} reduces computational cost of attention layers by either pruning or merging similar tokens. It has been explored across video classification~\cite{bolya2023tome,choudhury2024don}, video-language understanding~\cite{shao2026holitom,yao2025timechat}, and video generation~\cite{wu2025importance,sun2025asymrnr}. %
These methods exploit token similarity, temporal redundancy, or importance scores to shorten the sequences processed by transformers. Among them, RLT~\cite{choudhury2024don} removes temporally repeated input video's patches for video classification and introduces learned run-length embeddings to encode their duration. 
Our token reduction scheme builds on this idea to reduce attention computation in pretrained video editors: we shorten intermediate token sequences within attention layers and restore the full sequences afterward, without additional training or learned embeddings.

Although both feature caching and token reduction are mainly designed for text-to-video generation, they can be easily adapted to video editing due to the shared diffusion backbone. However, unlike standard generation, which synthesizes a single target video stream, video editors jointly processes tokens for both source conditioning and target synthesis. 
In this work, we demonstrate that a naive adaptation that applies a uniform reuse policy to all tokens degrades rapidly under tight compute budgets. As it was originally designed for generation, the reuse policy overlooks the distinct semantic roles of each token, motivating our role-aware approach that maintains separate controls for source and target tokens.

\paragraph{Acceleration for Video Editing.}
Beyond adapting acceleration techniques from generation, several methods have been developed specifically for video editing. Some require finetuning the model for few-step sampling~\cite{wang2026liveedit} and sparse attention processing~\cite{shao2026liveditor}.
In addition to these training-based approaches, only a few works accelerate video editing in a training-free manner~\cite{li2024vidtome,liu2026accelerating}. VidToMe~\cite{li2024vidtome} merges video tokens across spatiotemporal dimensions to reduce the computational cost of attention operations in training-free video editing models. Our framework instead accelerates pretrained video editors, and independently controls caching and temporal token reduction according to their token roles.
Like us, HetCache~\cite{liu2026accelerating} combines caching and mask-guided token reduction to accelerate video editing models, but requires an explicit supervision with an input mask.
By contrast, our approach does not assume such masks are provided, making it broadly applicable to a variety of off-the-shelf video editors, and not only for localized editing tasks. %

\begin{figure*}[t]
\centering
\includegraphics[width=\textwidth]{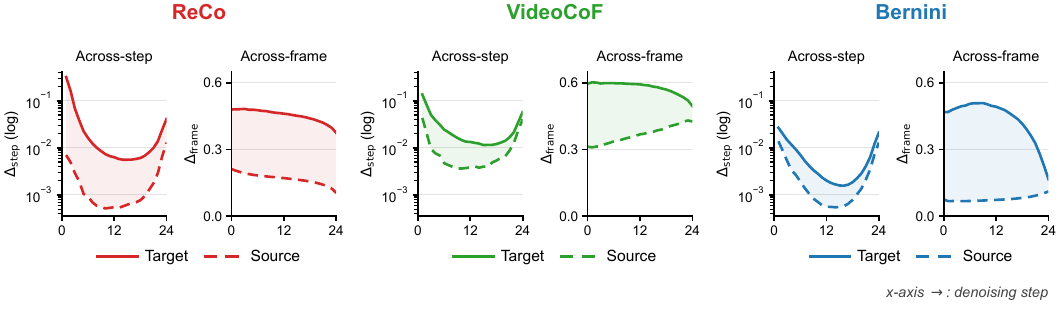}
\vspace{-20pt}
\caption{\textbf{Not all tokens are equal.}
As shown for three video editors (\textcolor[HTML]{D62728}{ReCo}, \textcolor[HTML]{2CA02C}{VideoCoF}, and \textcolor[HTML]{1F77B4}{Bernini}), source video features vary substantially less than target features, both across denoising steps (left plots) and adjacent frames (right plots).
This consistent asymmetry motivates our role-aware acceleration method, which enables more aggressive caching and token reduction for source tokens.
}

\label{fig:wan-target-variation}
\end{figure*}

\section{Method}
\label{sec:method}
In this section, we first provide background related to video editing and two complementary acceleration mechanisms (\cref{sec:method-prelim}). We then analyze source--target feature variation across denoising steps and adjacent frames (\cref{sec:analysis}). This analysis motivates our role-aware acceleration framework, which augments existing feature caching and temporal token reduction methods with separate controls for source and target tokens. Finally, we optimize control parameters through a budget-aware policy search (\cref{sec:method-framework}).

\subsection{Preliminaries}
\label{sec:method-prelim}

\paragraph{Video editing and token roles.}
Given a source video and an editing instruction, a pretrained video diffusion editor iteratively denoises a target latent video toward the edited output. Transformer blocks process spatiotemporal tokens representing the supplied source video and the target video being synthesized, either jointly in one backbone~\cite{yang2025videocof} or through a separate conditioning branch~\cite{zhang2026incontext}. We refer to each token group as a \emph{stream}, indexed by its role $r\in\{\mathrm{src},\mathrm{tgt}\}$. Let $\mathcal I_r$ be the full token set of stream $r$, and let $h_t^{r,i}(f,p)$ denote its input feature after timestep modulation at denoising step $t$, transformer block $i$, latent frame $f$, and spatial position $p$. Even when the source input is fixed, these intermediate features can change across denoising steps.
We write $Q_t^{r,i}$, $K_t^{r,i}$, $V_t^{r,i}$, and $O_t^{r,i}$ for the corresponding attention queries, keys, values, and outputs, with head dimension $d$. Throughout, we use $\operatorname{dist}(\cdot,\cdot)$ to denote a feature distance function.

\paragraph{Feature caching across denoising steps.}
Feature caching exploits similarity between intermediate representations across denoising steps by storing previously computed features and reusing them at later steps. Following TeaCache~\cite{liu2025timestep}, we quantify consecutive-step feature variation as:
\begin{equation}
\Delta_{\mathrm{step}}^{(r,i)}(t)
=\mathbb E_{(f,p)\in\mathcal I_r}\!\left[
\operatorname{dist}\!\left(h_t^{r,i}(f,p),h_{t-1}^{r,i}(f,p)\right)\right]
\label{eq:cross-step-variation}
\end{equation}
Low $\Delta_{\mathrm{step}}^{(r,i)}(t)$ suggests an opportunity to reuse similar features across steps. Let $a_t^r\in\{0,1\}$ indicate a decision to compute ($1$) or reuse ($0$) a  feature at timestep $t$. We denote method-specific caching controls, such as reuse thresholds or schedule parameters, by $\theta_r$. %
Representative methods include EasyCache~\cite{zhou2025easycache} and DiCache~\cite{bu2026dicache}, which make adaptive reuse decisions during inference, and MagCache~\cite{ma2026magcache}, which estimates reuse error from calibrated feature statistics.

\paragraph{Temporal token reduction within a step.}
Temporal token reduction exploits similarity across video frames to shorten the sequence processed by attention. %
Following RLT~\cite{choudhury2024don}, we define a token-level distance score and quantify adjacent-frame feature variation by averaging these scores:
\begin{equation}
\begin{aligned}
S_t^{r,i}(f,p)
&=\operatorname{dist}\!\left(h_t^{r,i}(f,p),h_t^{r,i}(f-1,p)\right)\\
\Delta_{\mathrm{frame}}^{(r,i)}(t)
&=\mathbb E_{f,p}\!\left[S_t^{r,i}(f,p)\right]
\end{aligned}
\label{eq:within-step-variation}
\end{equation}
Smaller $S_t^{r,i}(f,p)$ indicates greater temporal similarity, while a low $\Delta_{\mathrm{frame}}^{(r,i)}(t)$ suggests an opportunity to reduce temporally repeated tokens. %
This token score is used to determine which tokens are eligible for reduction by using a predefined token setting $\rho_r$, which can be a threshold as in RLT~\cite{choudhury2024don} or top $K$ tokens with lowest scores as in our method.
We denote a set of removal tokens by $\mathcal E_r\subset\mathcal I_r$  and the number of removed tokens by $n_t^{r,i}$. The removed and retained token sets are $\mathcal D_t^{r,i}$ and $\mathcal R_t^{r,i}=\mathcal I_r\setminus\mathcal D_t^{r,i}$, respectively.

\medskip
Caching and token reduction thus address two complementary axes of computation: caching reduces how often intermediate features are computed across denoising steps, while token reduction lowers attention cost within a computed step. We study both mechanisms as training-free accelerators for pretrained video editors.

\subsection{Source--Target Asymmetry}
\label{sec:analysis}
Prior works analyze feature similarities across denoising steps to identify opportunities for acceleration, predominantly through feature caching~\cite{liu2025timestep,zhou2025easycache,zhao2025real}.
However, these prior work treat all tokens equally, without accounting for their semantic roles. We investigate whether the distinct semantic roles of source and target tokens are reflected in their feature dynamics, examining their behavior not only across denoising steps but also across adjacent frames. 

Our key observation is that source features vary less than target features across both axes. We quantify this asymmetry across three editors spanning both architectural families: single-backbone models that jointly process source and target tokens (VideoCoF~\cite{yang2025videocof} and Bernini~\cite{bernini}), and ControlNet-style models with a separate conditioning branch (ReCo~\cite{zhang2026incontext}).
We measure the across-step and adjacent-frame variation (\cref{eq:cross-step-variation,eq:within-step-variation}) using cosine distance for the $\operatorname{dist}$() operation.

\Cref{fig:wan-target-variation} reveals architecture-dependent differences in both the magnitude and evolution of the source--target variation gap. 
Across denoising steps, feature variation follows a U-shaped pattern, similar to that observed in video generation~\cite{liu2025timestep,zhou2025easycache}.
However, the source--target gap is substantially larger in ReCo (the ControlNet-style model) than in VideoCoF and Bernini (the single-backbone models). Across adjacent frames, the gap remains pronounced throughout denoising in ReCo, whereas it narrows considerably toward later steps in VideoCoF and Bernini.
Nevertheless, across all three editors, source features consistently exhibit less variation than target features along both axes.
Quantitatively, across steps, the average target-to-source variation ratios are $\ReCoCrossStepTargetSource{}\times$ for ReCo, $\VideoCoFCrossStepTargetSource{}\times$ for VideoCoF, and $\BerniniCrossStepTargetSource{}\times$ for Bernini, on average.
Across adjacent frames, the corresponding ratios are $\ReCoWithinStepTargetSource{}\times$, $\VideoCoFWithinStepTargetSource{}\times$, and $\BerniniWithinStepTargetSource{}\times$.

Motivated by this key insight, we maintain separate acceleration controls by token roles, along two complementary axes: reusing source features more frequently across denoising steps and reducing temporally repeated source tokens more aggressively within each step. 

\subsection{Role-Aware Acceleration}
\label{sec:method-framework}

\begin{figure}[t]
    \centering
    \includegraphics[width=\linewidth]{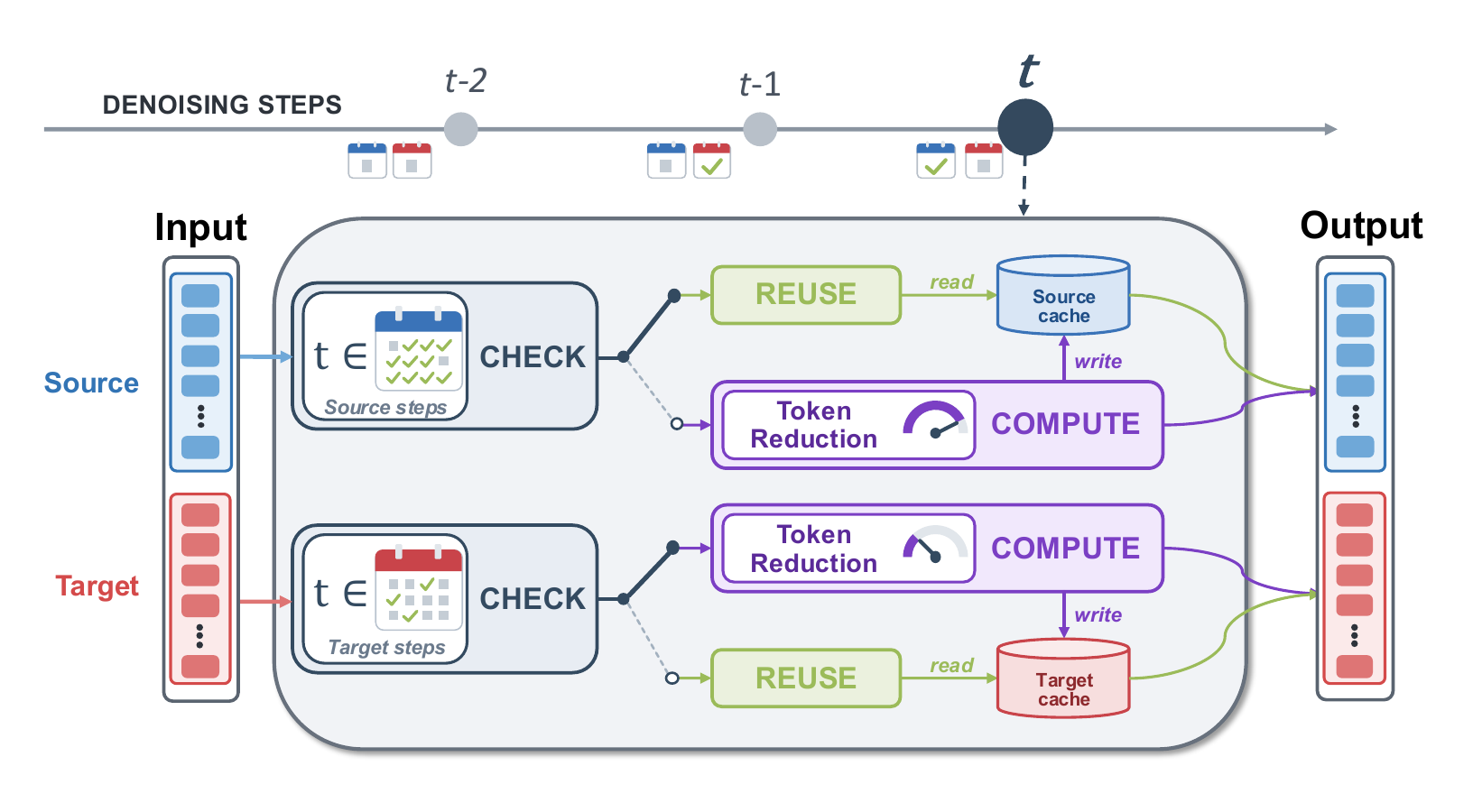}
    \caption{\textbf{Overview of our role-aware acceleration framework.}
    At each denoising step $t$, the source and target streams independently check their respective caching decisions to either \textsc{Reuse} cached features or \textsc{Recompute} them via temporal token reduction.
    Both the stream-specific caching controls and token-reduction settings are determined for each given compute budget by our budget-aware policy search.
    }
    \vspace{-2mm}
    \label{fig:method-overview}
\end{figure}

Next, we propose a framework that independently controls feature caching and temporal token reduction for source and target tokens.
Given a compute budget expressed in relative FLOPs, our framework applies role-specific caching and token-reduction settings, as illustrated in \cref{fig:method-overview}.

\subsubsection{Role-Aware Policy Execution}
\label{sec:method-execution}

Given role-specific caching controls $\theta_r$ and token-reduction settings $\rho_r$, each stream either reuses cached features or recomputes them with temporal token reduction.
For recomputed streams, we remove eligible tokens with the smallest distances to the features at the same spatial positions in the preceding frame, compute attention over the retained tokens, and restore the removed outputs afterward.
The streams retain access to each other's cached $KV$ attention when the other stream is not recomputed.

\begin{figure*}[t]
    \centering
    \includegraphics[width=\textwidth]{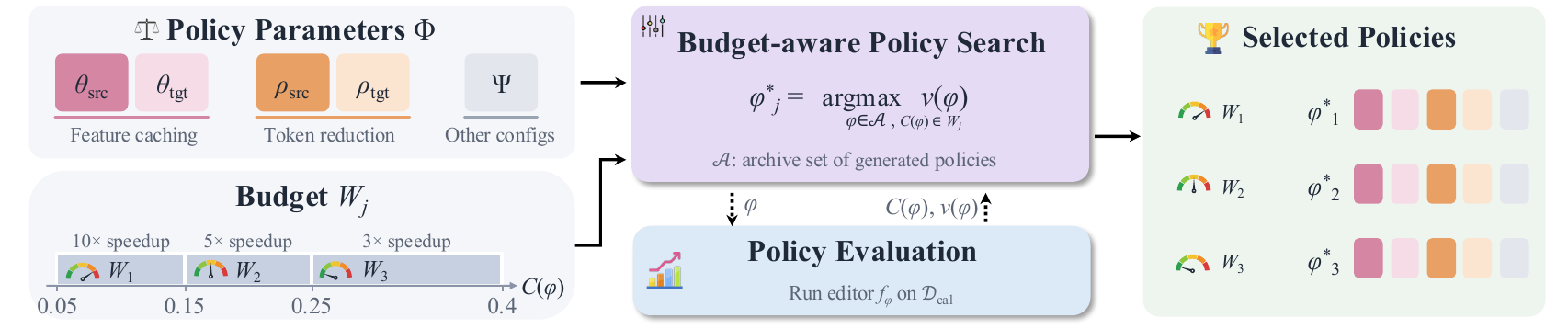}
    \caption{\textbf{Budget-aware policy search.}
    Each candidate policy comprises five color-coded parameters:
source caching $\theta_{\rm src}$, target caching $\theta_{\rm tgt}$,
source token reduction $\rho_{\rm src}$, target token reduction
$\rho_{\rm tgt}$, and additional configuration options $\Psi$. Given 3 predefined compute-budget windows $\{W_j\}_{j=1}^{3}$ which correspond to $10\times$, $5\times$, and $3\times$ speedups, the search iteratively proposes candidate policies and evaluates them on the calibration set $\mathcal{D}_{\rm cal}$ to measure reference-based VQA $v(\phi)$ and relative FLOPs $C(\phi)$. For each budget window, the search returns the evaluated policy with the highest VQA score subject to $C(\phi)\in W_j$. %
    }
    \label{fig:bps-algorithm}
\end{figure*}

\paragraph{Feature caching.}
\label{sec:method-caching}
We apply the base caching criterion separately to each stream using
its selected controls $\theta_r$, maintaining independent cache histories and role-specific controls between source and target tokens. 
For EasyCache and DiCache, $\theta_r$ is the role-specific threshold used to determine whether to reuse cached features by comparing it with the estimated feature change in stream $r$. For our MagCache
adaptation, it determine the number of skipped steps allocated to
each stream, yielding separate reuse schedules between source and target.

When only stream $r$ is recomputed, we preserve cross-stream attention using cached keys and values from the other stream $\bar r$.
With key--value caching enabled, its fresh queries attend to both its own fresh keys and values and those cached at the most recent recomputation step $\tau_{\bar r}(t)$ of stream $\bar r$:
\begin{equation}
O_t^{r,i}=\sigma\!\left(
\frac{Q_t^{r,i}[K_t^{r,i};K_{\tau_{\bar r}(t)}^{\bar r,i}]^{\mathsf T}}{\sqrt d}
\right)[V_t^{r,i};V_{\tau_{\bar r}(t)}^{\bar r,i}].
\label{eq:stream-aware-kv-context}
\end{equation}

Here $[\cdot;\cdot]$ denotes concatenation along the token dimension, and $\sigma$ is Softmax operator.
The reused stream retrieves its cached block features, skipping its query and feed-forward computations.
Further caching implementation details are provided in \arxivtext{\cref{sec:suppl-stream-caching}}{the supplementary material}.

\paragraph{Temporal token reduction.}
\label{sec:method-token-reduction}
For recomputed streams, we instantiate the distance function in \cref{eq:within-step-variation} as cosine distance, $1-\cos(\cdot,\cdot)$.
Temporal restoration anchors, including the first latent frame, are always retained; $\mathcal E_r\subset\mathcal I_r$ denotes the remaining tokens eligible for removal.

\emph{Role-specific token selection.}
We apply token reduction separately to source and target streams. Given a reduction setting $\rho_r$ for stream $r$, we determine the number $n_t^{r,i}$ of tokens to remove and select the eligible tokens with the smallest distance scores $S_t^{r,i}$:
\begin{equation}
\begin{aligned}
\mathcal D_t^{r,i}&=\operatorname{TopK}_{(f,p)\in\mathcal E_r}\!\left(S_t^{r,i},n_t^{r,i}\right),\\
\mathcal R_t^{r,i}&=\mathcal I_r\setminus\mathcal D_t^{r,i}.
\end{aligned}
\label{eq:stream-aware-token-selection}
\end{equation}
Here $\operatorname{TopK}(S,n)$ selects the $n$ smallest scores.
A shared reduction ratio removes an equal fraction of tokens from both streams despite their different inter-frame feature variations. Separate controls instead enable more aggressive reduction on the redundant source stream while preserving more tokens in the target stream.

\emph{Reduced attention and restoration.}
For each recomputed stream, we project the full token sequence into queries, keys, and values, then retain only the selected tokens in $\mathcal R_t^{r,i}$ for attention.
We denote the reduced attention outputs by $\widetilde O$.
When both streams are recomputed, attention uses their combined retained tokens:
\begin{equation}
\begin{gathered}
\widetilde O_t^i=\operatorname{Softmax}\!\left(
\frac{Q_t^i[\mathcal R_t^i]K_t^i[\mathcal R_t^i]^{\mathsf T}}{\sqrt d}
\right)V_t^i[\mathcal R_t^i],\\
\mathcal R_t^i=\mathcal R_t^{\mathrm{src},i}\cup\mathcal R_t^{\mathrm{tgt},i}.
\end{gathered}
\label{eq:reduced-self-attention}
\end{equation}
Here $Q[\mathcal R]$, $K[\mathcal R]$, and $V[\mathcal R]$ select the queries, keys, and values indexed by the retained token set $\mathcal R$.
For each removed token $(f,p)$ in stream $r$, let $f^*<f$ be the nearest preceding frame in which the token at position $p$ was retained. We restore its attention output by copying:
\begin{equation}
O_t^{r,i}(f,p)=\widetilde O_t^{r,i}(f^*,p).
\label{eq:token-restoration}
\end{equation}
The restored outputs are placed at their original positions before output projection, preserving the full output sequence for the next transformer block while reducing the attention computation.

\subsubsection{Budget-Aware Policy Search}
\label{sec:method-composition}

Caching reduces how often features are computed, while token reduction reduces attention cost within recomputed steps.
Since different combinations can yield similar compute costs but different editing quality, we jointly search for source- and target-specific controls under a given compute budget.
Given a policy space, compute-budget windows, and a small calibration set, the search returns the best evaluated feasible policy for each window, as illustrated in \cref{fig:bps-algorithm}.

\paragraph{Policy space and budget windows.}
We collect the caching controls $\theta_r$ and token-reduction settings $\rho_r$ defined in \cref{sec:method-prelim} into a candidate policy $\phi=(\theta_{\rm src},\theta_{\rm tgt},\rho_{\rm src},\rho_{\rm tgt},\Psi)$, where $\Psi$ contains additional configuration options, such as mandatory recomputation steps and maximum consecutive reuse steps.
The search space $\Phi$ comprises the allowed combinations of these controls for a given editor and caching method.
We specify $K$ compute-budget windows $W_j=[b_j-\epsilon_j,b_j+\epsilon_j]$, indexed by $j\in\{1,\ldots,K\}$, where $b\in(0,1)$ is an anchor budget expressed in relative FLOPs and $\epsilon_j$ is its tolerance.
Our objective is to maximize the VQA~\cite{lin2024evaluating}--video editing metric--within each window.

\paragraph{Calibration evaluation.}
We evaluate the accelerated editor $f_\phi$ on a small calibration set $\mathcal D_{\rm cal}$ of triplets $(\mathbf v^{\rm src},c,\mathbf v^{\rm ref})$, comprising a source video, an edit instruction, and the corresponding reference output from the vanilla editor.
Each evaluation measures relative FLOPs $C(\phi)$ and reference-based VQA $v(\phi)$, which determine the candidate's compute budget and editing quality, respectively.

\paragraph{Policy selection.}
Let $\mathcal{A}$ denote the archive of evaluated policies and their measurements. We select the highest-VQA evaluated policy within each budget window:
\begin{equation}
\phi_j^*=\operatorname*{arg\,max}_{\phi\in \mathcal{A}:\,C(\phi)\in W_j}v(\phi).
\label{eq:budget-policy-selection}
\end{equation}
An empty window receives an additional refinement search; if no feasible candidate is found, it is reported as unfilled.
Only the selected policies are evaluated on held-out test videos.

Selecting a policy is a constrained combinatorial optimization problem over the all possible combinations of caching and token-reduction controls.
To realize our budget-aware policy search, we adopt an evolutionary optimization strategy, inspired by prior work that uses evolutionary search to accelerate image generation~\cite{zhang2024token}. This allows to optimally explore the policy space parameters using our well-defined selection objective and compute budget windows, without requiring gradients. Additional details are provided in \arxivtext{\cref{sec:suppl-policy-search}}{the supplementary material}.

\section{Evaluation}
\label{sec:experiments}

\subsection{Setup}
\label{sec:experimental-setup}

\paragraph{Data and base models.}
We evaluate on 100 random test videos from the ReCo-Bench test set, uniformly spanning all four of its editing tasks: Add, Remove, Replace, and Style. For base video editing models, we conduct primary experiments on ReCo~\cite{zhang2026incontext}, Bernini-R~\cite{bernini}, and VideoCoF~\cite{yang2025videocof} for generalization purpose.
Our budget-aware policy search runs offline calibration on a set of four video cases to determine optimal acceleration settings which are then evaluated on the held-out test samples. Furthermore, to test cross-dataset generalization, we directly transfer these calibrated policies to a second benchmark, OpenVE-Bench~\cite{he2025openve-3m}.

\begin{table*}[t]
  \centering
  \small
  \setlength{\tabcolsep}{4pt}
  \definecolor{tableStandard}{RGB}{153,204,153}
\definecolor{tableAggressive}{RGB}{255,171,102}
\definecolor{tableExtreme}{RGB}{230,153,153}
\newcommand{\tableRuleFill}[2]{%
  \noalign{\begingroup\color{#1}%
    \hrule height\dimexpr#2\relax
    \kern-\dimexpr#2\relax
  \endgroup}%
}
\newcommand{\tablePairRule}[2]{%
  \tableRuleFill{#1!10}{\aboverulesep+\cmidrulewidth+\belowrulesep}%
  \cmidrule(lr){2-#2}%
}
\newcommand{\tableSectionRule}[2]{%
  \noalign{%
    {\color{#1}\hrule height\aboverulesep}%
    {\color{black}\hrule height\lightrulewidth}%
    {\color{#2}\hrule height\belowrulesep}%
  }%
}

  \caption{Results on ReCo-Bench at standard, aggressive, and extreme acceleration levels. Darker shades highlight our variants. Speedup is measured by FLOPs, $1/C$. Within each baseline–ours pair, \textbf{bold} marks the better quality score. %
  }
  \label{tab:main-recobench}
  \resizebox{\textwidth}{!}{%
    \begin{tabular}{c l cccc cccc cccc}
\toprule
 &  & \multicolumn{4}{c}{ReCo} & \multicolumn{4}{c}{VideoCoF} & \multicolumn{4}{c}{Bernini-R} \\
\cmidrule(lr){3-6}
\cmidrule(lr){7-10}
\cmidrule(lr){11-14}
 & Method & Speedup$\uparrow$ & VQA$\uparrow$ & DOVER$\uparrow$ & LPIPS$\downarrow$ & Speedup$\uparrow$ & VQA$\uparrow$ & DOVER$\uparrow$ & LPIPS$\downarrow$ & Speedup$\uparrow$ & VQA$\uparrow$ & DOVER$\uparrow$ & LPIPS$\downarrow$ \\
\midrule
 & Vanilla & $1.00\times$ & - & 0.488 & 0.000 & $1.00\times$ & - & 0.622 & 0.000 & $1.00\times$ & - & 0.631 & 0.000 \\
\tableSectionRule{white}{tableStandard!10}
\rowcolor{tableStandard!10} \cellcolor{tableStandard!10} & EasyCache & $2.98\times$ & 7.66 & 0.397 & 0.146 & $2.71\times$ & \textbf{8.50} & 0.613 & \textbf{0.054} & $3.00\times$ & 8.22 & 0.637 & 0.081 \\
\rowcolor{tableStandard!40} \cellcolor{tableStandard!10} & \quad + Ours & $3.11\times$ & \textbf{8.17} & \textbf{0.488} & \textbf{0.108} & $2.94\times$ & 8.17 & \textbf{0.627} & 0.058 & $2.70\times$ & \textbf{8.27} & \textbf{0.649} & \textbf{0.062} \\
\tablePairRule{tableStandard}{14}
\rowcolor{tableStandard!10} \cellcolor{tableStandard!10} & MagCache & $2.50\times$ & \textbf{8.83} & 0.479 & \textbf{0.068} & $3.12\times$ & \textbf{8.20} & 0.609 & 0.065 & $2.78\times$ & 8.28 & 0.635 & \textbf{0.076} \\
\rowcolor{tableStandard!40} \cellcolor{tableStandard!10} & \quad + Ours & $2.62\times$ & 8.53 & \textbf{0.486} & 0.075 & $3.12\times$ & 8.19 & \textbf{0.615} & \textbf{0.061} & $3.23\times$ & \textbf{8.34} & \textbf{0.640} & 0.106 \\
\tablePairRule{tableStandard}{14}
\rowcolor{tableStandard!10} \cellcolor{tableStandard!10} & DiCache & $2.64\times$ & \textbf{8.24} & 0.474 & \textbf{0.093} & $2.78\times$ & \textbf{7.81} & \textbf{0.613} & \textbf{0.061} & $2.70\times$ & \textbf{8.06} & 0.639 & \textbf{0.068} \\
\rowcolor{tableStandard!40} \cellcolor{tableStandard!10}\multirow[c]{-6}{*}[\dimexpr(1\aboverulesep+3\belowrulesep+2\cmidrulewidth)/2\relax]{\rotatebox[origin=c]{90}{\shortstack{\textit{Standard: $\approx3\times$}}}} & \quad + Ours & $3.07\times$ & 8.09 & \textbf{0.479} & 0.104 & $2.87\times$ & 7.16 & \textbf{0.613} & 0.118 & $2.97\times$ & 7.91 & \textbf{0.652} & 0.119 \\
\tableSectionRule{tableStandard!10}{tableAggressive!10}
\rowcolor{tableAggressive!10} \cellcolor{tableAggressive!10} & EasyCache & $5.03\times$ & 4.77 & 0.290 & 0.346 & $4.89\times$ & \textbf{6.44} & 0.579 & \textbf{0.107} & $4.73\times$ & 6.52 & 0.623 & \textbf{0.135} \\
\rowcolor{tableAggressive!40} \cellcolor{tableAggressive!10} & \quad + Ours & $5.23\times$ & \textbf{6.65} & \textbf{0.454} & \textbf{0.180} & $5.53\times$ & 5.88 & \textbf{0.603} & 0.121 & $5.15\times$ & \textbf{7.12} & \textbf{0.676} & 0.186 \\
\tablePairRule{tableAggressive}{14}
\rowcolor{tableAggressive!10} \cellcolor{tableAggressive!10} & MagCache & $5.00\times$ & 3.23 & 0.097 & 0.485 & $5.00\times$ & 4.08 & 0.407 & 0.261 & $4.55\times$ & 5.45 & 0.613 & 0.215 \\
\rowcolor{tableAggressive!40} \cellcolor{tableAggressive!10} & \quad + Ours & $5.69\times$ & \textbf{5.86} & \textbf{0.430} & \textbf{0.235} & $5.50\times$ & \textbf{6.06} & \textbf{0.588} & \textbf{0.147} & $4.73\times$ & \textbf{7.02} & \textbf{0.651} & \textbf{0.152} \\
\tablePairRule{tableAggressive}{14}
\rowcolor{tableAggressive!10} \cellcolor{tableAggressive!10} & DiCache & $4.77\times$ & 4.78 & 0.294 & 0.303 & $4.73\times$ & 5.15 & 0.454 & 0.182 & $4.69\times$ & 5.06 & 0.444 & 0.244 \\
\rowcolor{tableAggressive!40} \cellcolor{tableAggressive!10}\multirow[c]{-6}{*}[\dimexpr(1\aboverulesep+3\belowrulesep+2\cmidrulewidth)/2\relax]{\rotatebox[origin=c]{90}{\shortstack{\textit{Aggressive: $\approx5\times$}}}} & \quad + Ours & $5.33\times$ & \textbf{5.72} & \textbf{0.446} & \textbf{0.229} & $5.14\times$ & \textbf{5.46} & \textbf{0.607} & \textbf{0.119} & $5.01\times$ & \textbf{6.56} & \textbf{0.677} & \textbf{0.217} \\
\tableSectionRule{tableAggressive!10}{tableExtreme!10}
\rowcolor{tableExtreme!10} \cellcolor{tableExtreme!10} & EasyCache & $5.31\times$ & 4.30 & 0.305 & 0.378 & $8.33\times$ & \textbf{4.33} & 0.433 & \textbf{0.217} & $8.33\times$ & 4.08 & 0.423 & 0.281 \\
\rowcolor{tableExtreme!40} \cellcolor{tableExtreme!10} & \quad + Ours & $8.58\times$ & \textbf{5.14} & \textbf{0.448} & \textbf{0.317} & $8.51\times$ & 3.48 & \textbf{0.451} & 0.278 & $8.09\times$ & \textbf{5.90} & \textbf{0.664} & \textbf{0.205} \\
\tablePairRule{tableExtreme}{14}
\rowcolor{tableExtreme!10} \cellcolor{tableExtreme!10} & MagCache & $8.33\times$ & 2.79 & 0.221 & 0.453 & $8.33\times$ & 4.65 & 0.531 & 0.176 & $8.33\times$ & 5.15 & 0.542 & \textbf{0.218} \\
\rowcolor{tableExtreme!40} \cellcolor{tableExtreme!10} & {\quad + Ours} & $8.76\times$ & \textbf{4.18} & \textbf{0.350} & \textbf{0.372} & $9.25\times$ & \textbf{5.53} & \textbf{0.555} & \textbf{0.173} & $9.27\times$ & \textbf{5.30} & \textbf{0.608} & 0.238 \\
\tablePairRule{tableExtreme}{14}
\rowcolor{tableExtreme!10} \cellcolor{tableExtreme!10} & DiCache & $7.08\times$ & 3.50 & 0.229 & 0.424 & $7.63\times$ & 4.30 & 0.434 & 0.217 & $10.32\times$ & 3.58 & 0.448 & 0.291 \\
\rowcolor{tableExtreme!40} \cellcolor{tableExtreme!10}\multirow[c]{-6}{*}[\dimexpr(1\aboverulesep+3\belowrulesep+2\cmidrulewidth)/2\relax]{\rotatebox[origin=c]{90}{\shortstack{\textit{Extreme: $\approx10\times$}}}} & \quad + Ours & $8.31\times$ & \textbf{3.80} & \textbf{0.340} & \textbf{0.373} & $8.67\times$ & \textbf{4.98} & \textbf{0.594} & \textbf{0.153} & $9.14\times$ & \textbf{4.95} & \textbf{0.646} & \textbf{0.268} \\
\tableRuleFill{tableExtreme!10}{\aboverulesep}
\bottomrule
\end{tabular}%
  }
\end{table*}

\begin{figure*}[t]
  \centering
  \includegraphics[width=\textwidth]{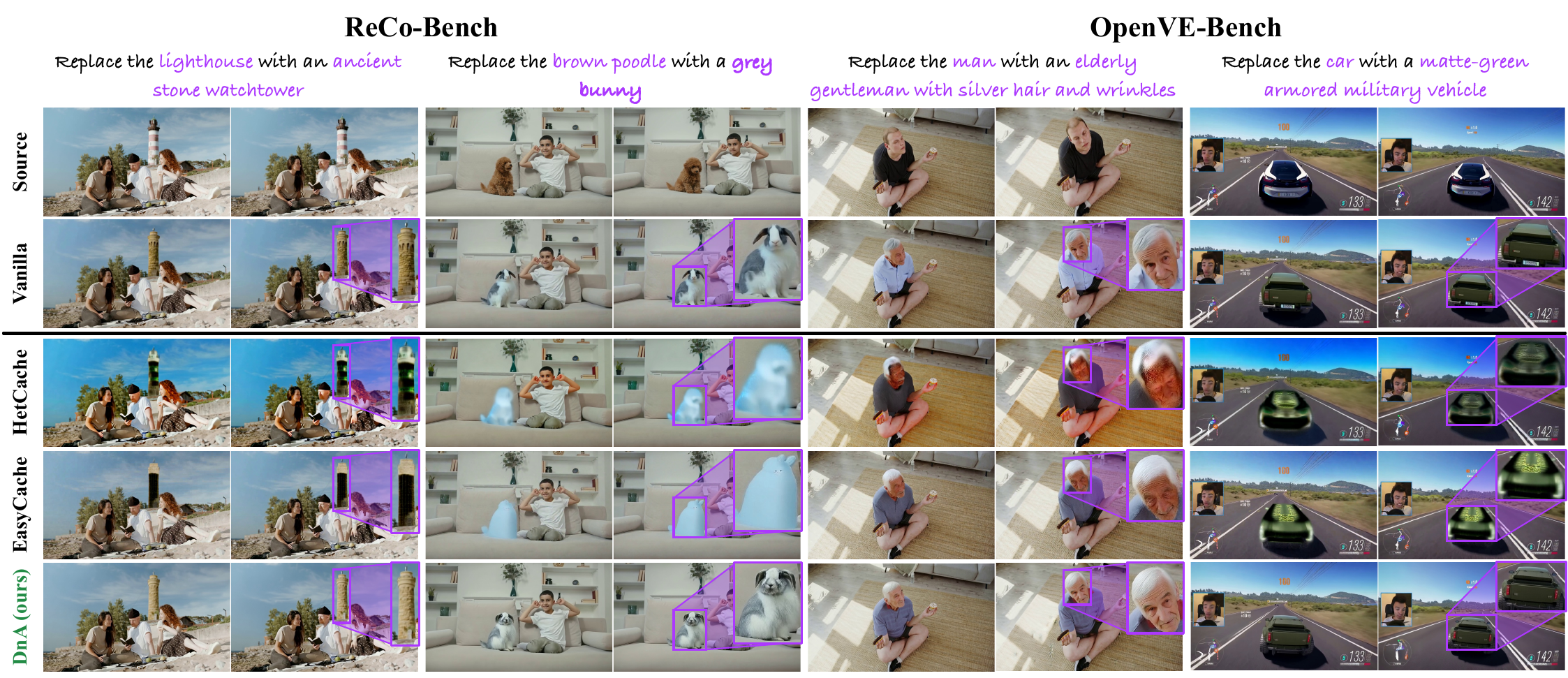}
  \caption{\textbf{Qualitative comparison using the Bernini-R editor at $5\times$ acceleration.} Across both benchmarks, our method better preserves the vanilla editor's visual quality and edit fidelity than competing methods, which exhibit more notable artifacts as highlighted in zoomed-in regions.}
  \label{fig:qualitative}
\end{figure*}

\paragraph{Compared methods.}
For EasyCache~\cite{zhou2025easycache}, MagCache~\cite{ma2026magcache}, and DiCache~\cite{bu2026dicache}, we evaluate both their naive adaptation to each editor and their variants integrated with our framework, combining role-specific caching, temporal token reduction, and policy search. Additionally, we compare against prior training-free video editing accelerators, HetCache~\cite{liu2026accelerating} and VidToMe~\cite{li2024vidtome}.

\paragraph{Evaluation metrics.}
Following prior work, we evaluate our method along two dimensions: inference efficiency and output quality.
We measure efficiency using compute budget $C\in(0,1]$, defined as the fraction of dense-inference FLOPs used by an accelerated run, and FLOPs speedup, defined as $1/C$.
We assess output quality using VQA, DOVER, and LPIPS.
VQA~\cite{lin2024evaluating} evaluates edit accuracy, content preservation, and overall visual quality relative to the vanilla output. DOVER~\cite{wu2023exploring} measures perceptual video quality without a reference on a 0--1 scale.
LPIPS measures perceptual distance from the vanilla output, with lower values indicating closer agreement.

Further implementation and evaluation details are included in \arxivtext{\cref{sec:suppl-implementation}}{the supplementary material}.

\subsection{Main results}
\label{sec:results-main}
\begin{table*}[t]
  \centering
  \small
  \setlength{\tabcolsep}{3pt}
  \caption{Ablations of budget-aware policy search (BPS) and semantic roles on ReCo near $C=0.2$. A checkmark indicates an enabled component; a dash indicates a disabled component. The first row uses naive caching; the remaining rows enable both caching and token reduction.}
  \label{tab:ablation}
  \resizebox{\textwidth}{!}{%
    \begin{tabular}{cc cccc cccc cccc}
\toprule
\multirow{2}{*}{BPS} & \multirow{2}{*}{Roles} & \multicolumn{4}{c}{EasyCache} & \multicolumn{4}{c}{MagCache-DP} & \multicolumn{4}{c}{DiCache} \\
\cmidrule(lr){3-6}
\cmidrule(lr){7-10}
\cmidrule(lr){11-14}
 &  & Speedup$\uparrow$ & VQA$\uparrow$ & DOVER$\uparrow$ & LPIPS$\downarrow$ & Speedup$\uparrow$ & VQA$\uparrow$ & DOVER$\uparrow$ & LPIPS$\downarrow$ & Speedup$\uparrow$ & VQA$\uparrow$ & DOVER$\uparrow$ & LPIPS$\downarrow$ \\
\midrule
-- & -- & $5.10\times$ & 4.20 & 0.364 & 0.454 & $5.00\times$ & 3.05 & 0.149 & 0.522 & $4.89\times$ & 4.90 & 0.334 & 0.330 \\
-- & $\checkmark$ & $5.96\times$ & 5.75 & \textbf{0.540} & 0.262 & $5.72\times$ & 5.75 & \textbf{0.492} & 0.257 & $5.22\times$ & 5.10 & 0.496 & 0.283 \\
$\checkmark$ & -- & $5.50\times$ & 4.20 & 0.386 & 0.364 & $5.77\times$ & 3.85 & 0.366 & 0.366 & $4.83\times$ & 4.40 & 0.407 & 0.335 \\
\rowcolor{cvprblue!8} $\checkmark$ & $\checkmark$ & $5.31\times$ & \textbf{6.40} & 0.524 & \textbf{0.221} & $5.69\times$ & \textbf{5.90} & 0.491 & \textbf{0.256} & $5.33\times$ & \textbf{5.25} & \textbf{0.507} & \textbf{0.251} \\
\bottomrule
\end{tabular}}%
\end{table*}

\emph{Our role-aware framework consistently improves caching baselines across architectures, yielding the largest gains with \textbf{less} compute budget.}
\Cref{tab:main-recobench} evaluates ReCo, VideoCoF, and Bernini-R at standard ($\approx3\times$), aggressive ($\approx5\times$), and extreme ($\approx10\times$) acceleration levels.
While prior work predominantly focuses on standard $1\text{--}3\times$ speedups, our approach maintains strong performance even to aggressive and extreme acceleration levels.
Remarkably, integrating our role-aware mechanism into EasyCache, MagCache, and DiCache improves their naive adaptations across all quality metrics (VQA, DOVER, and LPIPS) and editing architectures.
On ReCo, our EasyCache variant achieves the best overall VQA and DOVER scores at both $5\times$ and $10\times$ acceleration, with similar improvements observed for our MagCache and DiCache variants.
Beyond ReCo, our method also yields similar gains on VideoCoF and Bernini-R, particularly at $5\times$ and $10\times$, demonstrating broad plug-and-play applicability across different video editing architectures.
\arxivtext{The complete results in \cref{sec:suppl-full-metrics} show that}{Additionally, we further provide complete results in the supplementary material, showing that}
our method significantly outperforms the standalone editing baselines, HetCache and VidToMe, across all metrics.

\emph{Our method transfers across benchmark datasets.}
We show that policies calibrated offline on ReCo-Bench transfer directly to OpenVE-Bench without dataset-specific tuning, maintaining superior quality-efficiency trade-offs across all acceleration regimes\arxivtext{, as shown in \cref{sec:suppl-openve}}{; see in the supplementary material}. These results demonstrate the robustness of our approach across datasets.

\begin{figure}[t]
  \centering
  \includegraphics[width=\linewidth]{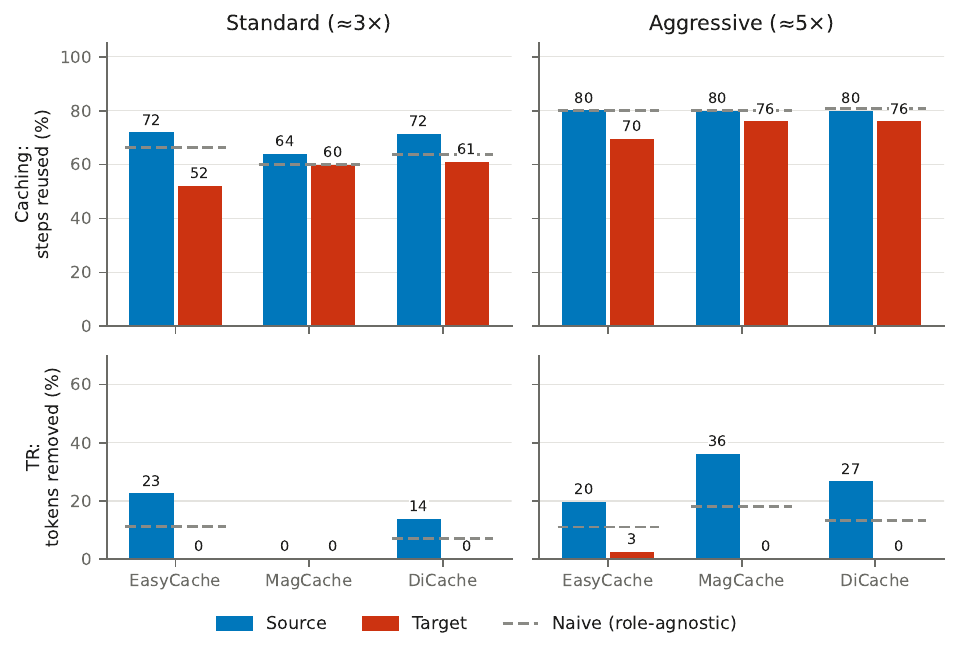}
  \caption{\textbf{Source and target computational budgets of our searched ReCo policies.} Top: percentage of the 25 denoising steps reusing each stream's cache, averaged over 100 cases. Bottom: percentage of tokens removed from each stream. Dashed grey marks naive whole-sequence caching (top) and an equal split of total token reduction (bottom).}
  \label{fig:policy-streams-reco}
\end{figure}

For qualitative results, \Cref{fig:qualitative} compares our method (\methodname{}) against the baselines. Specifically, at $5\times$ acceleration, our method better preserves object identity and scene details than competitive counterparts, delivering high edit fidelity comparable to that of the vanilla model.
Additionally, \cref{fig:policy-streams-reco} shows how the searched ReCo policies allocate compute at standard and aggressive acceleration: source features are reused more often than target features, and token reduction predominantly removes source tokens. The corresponding analyses for all three editors and acceleration levels are provided in \arxivtext{\cref{sec:suppl-policy-behavior}}{the supplementary material}.

\subsection{Ablations}
\label{sec:results-ablation-main}

\Cref{tab:ablation} evaluates budget-aware policy search (BPS) and semantic-role awareness on ReCo near $C=0.2$ across EasyCache, MagCache-DP, and DiCache. The first row uses naive caching, while the remaining rows combine feature caching and temporal token reduction.

\paragraph{Semantic-role awareness.}
\emph{Separating source and target policies improves both visual quality and compute allocation.}
Even without budget-aware policy search (BPS), manual role-aware policies consistently outperform naive caching across all three caching baselines. With BPS enabled, removing role awareness degrades all metrics at similar speedups; for example, EasyCache VQA drops from 6.60 to 3.98. These results highlight the importance of allocating compute according to distinct token roles.

\paragraph{Budget-aware policy search.}
\emph{BPS further improves quality by jointly optimizing caching and token reduction settings across source and target tokens.}
For the manual role-aware baseline (row 2 in \cref{tab:ablation}), we evaluate multiple hand-tuned combinations of source/target caching and temporal token reduction---ranging from conservative settings at looser budgets to aggressive reuse and reduction at tighter budgets---and report the highest-VQA configuration.
Compared with manually tuned role-aware policies, BPS consistently improves VQA and LPIPS across all three caching methods. Together, combining role awareness and BPS provides the strongest quality--compute trade-off.

\section{Summary and Conclusions}

In this work, we identify a consistent source-target asymmetry in video editing models, where source features exhibit greater redundancy than target features across denoising steps and adjacent frames. Building on this observation, we introduce DnA, a training-free, role-aware acceleration framework that independently optimizes caching and temporal token reduction for source and target streams. Experiments across three video editing architectures demonstrate improved quality-compute trade-offs, particularly under tight computational budgets.

While DnA improves inference efficiency, it requires an upfront policy search involving multiple runs and VQA evaluations on a small calibration set. However, this one-time calibration produces policies that generalize across datasets. More broadly, our findings suggest a principle: not all tokens serve the same role, nor do they require the same computation. We envision role-aware computation as a framework for allocating resources according to each token's function, redundancy, and contribution to the output, extending beyond video editing to diverse architectures and modalities.

\section*{Acknowledgments}
This work was partially supported by a research gift from Decart and the Empire AI Postdoctoral Fellowship. It also utilized computational resources provided by the Cornell G3 AI computing cluster. Access to these resources was supported in part through the Cornell AI Initiative. We gratefully acknowledge use of the research computing resources of the Empire AI Consortium, Inc, with support from Empire State Development of the State of New York, the Simons Foundation, and the Secunda Family Foundation~\cite{Bloom2025EmpireAI}.

{
    \small
    \bibliography{main}

\begin{thebibliography}{38}
\providecommand{\natexlab}[1]{#1}
\providecommand{\url}[1]{\texttt{#1}}
\expandafter\ifx\csname urlstyle\endcsname\relax
  \providecommand{\doi}[1]{doi: #1}\else
  \providecommand{\doi}{doi: \begingroup \urlstyle{rm}\Url}\fi

\bibitem[Bai et~al.(2026)Bai, Wang, Ouyang, Yu, Wang, Wang, Cheng, Ma, Zeng,
  Liu, Xu, Shen, and Chen]{bai2026scaling}
Qingyan Bai, Qiuyu Wang, Hao Ouyang, Yue Yu, Hanlin Wang, Wen Wang, Ka~Leong
  Cheng, Shuailei Ma, Yanhong Zeng, Zichen Liu, Yinghao Xu, Yujun Shen, and
  Qifeng Chen.
\newblock Scaling instruction-based video editing with a high-quality synthetic
  dataset.
\newblock In \emph{Proceedings of the IEEE/CVF Conference on Computer Vision
  and Pattern Recognition}, pages 37971--37981, 2026.

\bibitem[{Blank} and {Deb}(2020)]{pymoo}
J. {Blank} and K. {Deb}.
\newblock pymoo: Multi-objective optimization in python.
\newblock \emph{IEEE Access}, 8:\penalty0 89497--89509, 2020.

\bibitem[Bloom et~al.(2025)Bloom, Brumberg, Fisk, Harrison, Hull,
  Ramasubramanian, Vliet, and Wing]{Bloom2025EmpireAI}
Stacie Bloom, Joshua~C. Brumberg, Ian Fisk, Robert~J. Harrison, Robert Hull,
  Melur Ramasubramanian, Krystyn~Van Vliet, and Jeannette Wing.
\newblock Empire {AI}: A new model for provisioning {AI} and {HPC} for academic
  research in the public good.
\newblock In \emph{Practice and Experience in Advanced Research Computing
  ({PEARC} '25)}, page~4, Columbus, OH, USA, 2025. ACM.

\bibitem[Bolya and Hoffman(2023)]{bolya2023token}
Daniel Bolya and Judy Hoffman.
\newblock Token merging for fast stable diffusion.
\newblock In \emph{Proceedings of the IEEE/CVF Conference on Computer Vision
  and Pattern Recognition (CVPR) Workshops}, pages 4599--4603, 2023.

\bibitem[Bolya et~al.(2023)Bolya, Fu, Dai, Zhang, Feichtenhofer, and
  Hoffman]{bolya2023tome}
Daniel Bolya, Cheng-Yang Fu, Xiaoliang Dai, Peizhao Zhang, Christoph
  Feichtenhofer, and Judy Hoffman.
\newblock Token merging: Your vit but faster.
\newblock In \emph{The Eleventh International Conference on Learning
  Representations}, 2023.

\bibitem[Bu et~al.(2026)Bu, Ling, Zhou, Wang, Zang, Lin, and
  Wang]{bu2026dicache}
Jiazi Bu, Pengyang Ling, Yujie Zhou, Yibin Wang, Yuhang Zang, Dahua Lin, and
  Jiaqi Wang.
\newblock {DiCache}: Let diffusion model determine its own cache.
\newblock In \emph{International Conference on Learning Representations}, 2026.

\bibitem[Choudhury et~al.(2024)Choudhury, Zhu, Liu, Niinuma, Kitani, and
  Jeni]{choudhury2024don}
Rohan Choudhury, Guanglei Zhu, Sihan Liu, Koichiro Niinuma, Kris~M Kitani, and
  L{\'a}szl{\'o}~A Jeni.
\newblock Don't look twice: Faster video transformers with run-length
  tokenization.
\newblock \emph{Advances in Neural Information Processing Systems},
  37:\penalty0 28127--28149, 2024.

\bibitem[Cohen et~al.(2024)Cohen, Kulikov, Kleiner, Huberman-Spiegelglas, and
  Michaeli]{cohen2024slicedit}
Nathaniel Cohen, Vladimir Kulikov, Matan Kleiner, Inbar Huberman-Spiegelglas,
  and Tomer Michaeli.
\newblock Slicedit: Zero-shot video editing with text-to-image diffusion models
  using spatio-temporal slices.
\newblock In \emph{Proceedings of the 41st International Conference on Machine
  Learning (ICML)}, pages 9109--9137, 2024.

\bibitem[Geyer et~al.(2024)Geyer, {Bar-Tal}, Bagon, and
  Dekel]{geyer2024tokenflow}
Michal Geyer, Omer {Bar-Tal}, Shai Bagon, and Tali Dekel.
\newblock {TokenFlow}: Consistent diffusion features for consistent video
  editing.
\newblock In \emph{International Conference on Learning Representations}, 2024.

\bibitem[Haghighi and Alahi(2026)]{haghighi2026sencache}
Yasaman Haghighi and Alexandre Alahi.
\newblock {SenCache}: Accelerating diffusion model inference via
  sensitivity-aware caching.
\newblock In \emph{Proceedings of the IEEE/CVF Conference on Computer Vision
  and Pattern Recognition (CVPR)}, pages 14295--14304, 2026.

\bibitem[He et~al.(2026)He, Wang, Zhang, Xue, Bu, Yang, Wen, and
  Xie]{he2025openve-3m}
Haoyang He, Jie Wang, Jiangning Zhang, Zhucun Xue, Xingyuan Bu, Qiangpeng Yang,
  Shilei Wen, and Lei Xie.
\newblock Openve-3m: A large-scale high-quality dataset for instruction-guided
  video editing.
\newblock In \emph{European conference on computer vision}. Springer, 2026.

\bibitem[Kahatapitiya et~al.(2025)Kahatapitiya, Liu, He, Liu, Jia, Zhang, Ryoo,
  and Xie]{kahatapitiya2025adaptive}
Kumara Kahatapitiya, Haozhe Liu, Sen He, Ding Liu, Menglin Jia, Chenyang Zhang,
  Michael~S. Ryoo, and Tian Xie.
\newblock Adaptive caching for faster video generation with diffusion
  transformers.
\newblock In \emph{Proceedings of the IEEE/CVF International Conference on
  Computer Vision (ICCV)}, pages 15240--15252, 2025.

\bibitem[Ku et~al.(2024)Ku, Wei, Ren, Yang, and Chen]{ku2024anyvv}
Max Ku, Cong Wei, Weiming Ren, Huan Yang, and Wenhu Chen.
\newblock Anyv2v: A tuning-free framework for any video-to-video editing tasks.
\newblock \emph{Transactions on Machine Learning Research}, 2024.
\newblock Reproducibility Certification.

\bibitem[Li et~al.(2025)Li, Lin, Zhang, Cai, Li, Guo, Xie, Meng, Zhu, and
  Han]{li2024svdquant}
Muyang Li, Yujun Lin, Zhekai Zhang, Tianle Cai, Xiuyu Li, Junxian Guo, Enze
  Xie, Chenlin Meng, Jun-Yan Zhu, and Song Han.
\newblock {SVDQuant}: Absorbing outliers by low-rank components for 4-bit
  diffusion models.
\newblock In \emph{International Conference on Learning Representations}, 2025.

\bibitem[Li et~al.(2024)Li, Ma, Yang, and Yang]{li2024vidtome}
Xirui Li, Chao Ma, Xiaokang Yang, and Ming-Hsuan Yang.
\newblock {VidToMe}: Video token merging for zero-shot video editing.
\newblock In \emph{Proceedings of the IEEE/CVF Conference on Computer Vision
  and Pattern Recognition}, pages 7486--7495, 2024.

\bibitem[Lin et~al.(2024)Lin, Pathak, Li, Li, Xia, Neubig, Zhang, and
  Ramanan]{lin2024evaluating}
Zhiqiu Lin, Deepak Pathak, Baiqi Li, Jiayao Li, Xide Xia, Graham Neubig,
  Pengchuan Zhang, and Deva Ramanan.
\newblock Evaluating text-to-visual generation with image-to-text generation.
\newblock In \emph{European Conference on Computer Vision}, pages 366--384.
  Springer, 2024.

\bibitem[Liu et~al.(2026{\natexlab{a}})Liu, Chen, Li, Chi, Sun, Li, Fu, Guo,
  Wu, Bai, and Yuan]{bernini}
Chenchen Liu, Junyi Chen, Lei Li, Lu Chi, Mingzhen Sun, Zhuoying Li, Yi Fu,
  Ruoyu Guo, Yiheng Wu, Ge Bai, and Zehuan Yuan.
\newblock Bernini: Latent semantic planning for video diffusion.
\newblock \emph{arXiv preprint arXiv:2605.22344}, 2026{\natexlab{a}}.

\bibitem[Liu et~al.(2025)Liu, Zhang, Wang, Wei, Qiu, Zhao, Zhang, Ye, and
  Wan]{liu2025timestep}
Feng Liu, Shiwei Zhang, Xiaofeng Wang, Yujie Wei, Haonan Qiu, Yuzhong Zhao,
  Yingya Zhang, Qixiang Ye, and Fang Wan.
\newblock Timestep embedding tells: It's time to cache for video diffusion
  model.
\newblock In \emph{Proceedings of the Computer Vision and Pattern Recognition
  Conference}, pages 7353--7363, 2025.

\bibitem[Liu et~al.(2026{\natexlab{b}})Liu, Lu, Zhang, Cai, Gao, Wang, Yap, and
  Chau]{liu2026accelerating}
Tianyi Liu, Ye Lu, Linfeng Zhang, Chen Cai, Jianjun Gao, Yi Wang, Kim-Hui Yap,
  and Lap-Pui Chau.
\newblock Accelerating diffusion-based video editing via heterogeneous caching:
  Beyond full computing at sampled denoising timestep.
\newblock In \emph{Proceedings of the IEEE/CVF Conference on Computer Vision
  and Pattern Recognition}, 2026{\natexlab{b}}.

\bibitem[Lyu et~al.(2025)Lyu, Si, Song, Yang, Qiao, Liu, and
  Wong]{lyu2025fastercache}
Zhengyao Lyu, Chenyang Si, Junhao Song, Zhenyu Yang, Yu Qiao, Ziwei Liu, and
  Kwan-Yee~K Wong.
\newblock {FasterCache}: Training-free video diffusion model acceleration with
  high quality.
\newblock In \emph{International Conference on Learning Representations}, pages
  33132--33156, 2025.

\bibitem[Ma et~al.(2025)Ma, Wei, Wang, Zhang, and Tian]{ma2026magcache}
Zehong Ma, Longhui Wei, Feng Wang, Shiliang Zhang, and Qi Tian.
\newblock {MagCache}: Fast video generation with magnitude-aware cache.
\newblock \emph{Advances in Neural Information Processing Systems}, 38, 2025.

\bibitem[{Pika Research}(2026)]{pika2026flex}
{Pika Research}.
\newblock Pika h3 flex technical deep dive.
\newblock \url{https://pika.art/blog/pika-h3-flex-research}, 2026.

\bibitem[Qi et~al.(2023)Qi, Cun, Zhang, Lei, Wang, Shan, and
  Chen]{qi2023fatezero}
Chenyang Qi, Xiaodong Cun, Yong Zhang, Chenyang Lei, Xintao Wang, Ying Shan,
  and Qifeng Chen.
\newblock Fatezero: Fusing attentions for zero-shot text-based video editing.
\newblock In \emph{Proceedings of the IEEE/CVF International Conference on
  Computer Vision}, pages 15932--15942, 2023.

\bibitem[Shao et~al.(2025)Shao, Tao, Qin, You, Sui, and Wang]{shao2026holitom}
Kele Shao, Keda Tao, Can Qin, Haoxuan You, Yang Sui, and Huan Wang.
\newblock {HoliTom}: Holistic token merging for fast video large language
  models.
\newblock \emph{Advances in Neural Information Processing Systems}, 38, 2025.

\bibitem[Shao et~al.(2026)Shao, Zhou, Li, Song, Zhong, Bai, and
  Xie]{shao2026liveditor}
Shitong Shao, Zikai Zhou, Haopeng Li, Yingwei Song, Wenliang Zhong, Lichen Bai,
  and Zeke Xie.
\newblock Liveditor-14b: Lightning unified video editing via in-context sparse
  attention.
\newblock In \emph{The Forty-Third International Conference on Machine
  Learning}, 2026.

\bibitem[Sun et~al.(2025)Sun, Tu, Liao, Jin, and Tao]{sun2025asymrnr}
Wenhao Sun, Rong-Cheng Tu, Jingyi Liao, Zhao Jin, and Dacheng Tao.
\newblock Asymrnr: Video diffusion transformers acceleration with asymmetric
  reduction and restoration.
\newblock In \emph{Forty-second International Conference on Machine Learning},
  2025.

\bibitem[Wang et~al.(2026)Wang, Zhao, Zhan, and Ma]{wang2026liveedit}
Xinyu Wang, Chongbo Zhao, Fangneng Zhan, and Yue Ma.
\newblock {LiveEdit}: Towards real-time diffusion-based streaming video
  editing.
\newblock In \emph{European Conference on Computer Vision}, pages 631--649.
  Springer, 2026.

\bibitem[Wu et~al.(2023)Wu, Zhang, Liao, Chen, Hou, Wang, Sun, Yan, and
  Lin]{wu2023exploring}
Haoning Wu, Erli Zhang, Liang Liao, Chaofeng Chen, Jingwen Hou, Annan Wang,
  Wenxiu Sun, Qiong Yan, and Weisi Lin.
\newblock Exploring video quality assessment on user generated contents from
  aesthetic and technical perspectives.
\newblock In \emph{Proceedings of the IEEE/CVF International Conference on
  Computer Vision (ICCV)}, pages 20144--20154, 2023.

\bibitem[Wu et~al.(2025)Wu, Xu, Le, and Samaras]{wu2025importance}
Haoyu Wu, Jingyi Xu, Hieu Le, and Dimitris Samaras.
\newblock Importance-based token merging for efficient image and video
  generation.
\newblock In \emph{2025 IEEE/CVF International Conference on Computer Vision
  (ICCV)}, pages 4983--4995. IEEE, 2025.

\bibitem[Xi et~al.(2025)Xi, Yang, Zhao, Xu, Li, Li, Lin, Cai, Zhang, Li,
  et~al.]{xi2025sparse}
Haocheng Xi, Shuo Yang, Yilong Zhao, Chenfeng Xu, Muyang Li, Xiuyu Li, Yujun
  Lin, Han Cai, Jintao Zhang, Dacheng Li, et~al.
\newblock Sparse {VideoGen}: Accelerating video diffusion transformers with
  spatial-temporal sparsity.
\newblock In \emph{Forty-second International Conference on Machine Learning},
  2025.

\bibitem[Yang et~al.(2026)Yang, Xie, Yang, Ma, Huang, Xu, and
  Wu]{yang2025videocof}
Xiangpeng Yang, Ji Xie, Yiyuan Yang, Yue Ma, Yan Huang, Min Xu, and Qiang Wu.
\newblock {VideoCoF}: Unified video editing with temporal reasoner.
\newblock In \emph{Proceedings of the IEEE/CVF Conference on Computer Vision
  and Pattern Recognition}, 2026.

\bibitem[Yao et~al.(2025)Yao, Li, Wei, Li, Ren, Liu, Ouyang, Wang, Li, Li,
  et~al.]{yao2025timechat}
Linli Yao, Yicheng Li, Yuancheng Wei, Lei Li, Shuhuai Ren, Yuanxin Liu, Kun
  Ouyang, Lean Wang, Shicheng Li, Sida Li, et~al.
\newblock Timechat-online: 80\% visual tokens are naturally redundant in
  streaming videos.
\newblock In \emph{Proceedings of the 33rd ACM International Conference on
  Multimedia}, pages 10807--10816, 2025.

\bibitem[Yin et~al.(2025)Yin, Zhang, Zhang, Freeman, Durand, Shechtman, and
  Huang]{yin2025slow}
Tianwei Yin, Qiang Zhang, Richard Zhang, William~T. Freeman, Fr{\'e}do Durand,
  Eli Shechtman, and Xun Huang.
\newblock From slow bidirectional to fast autoregressive video diffusion
  models.
\newblock In \emph{Proceedings of the IEEE/CVF Conference on Computer Vision
  and Pattern Recognition (CVPR)}, pages 22963--22974, 2025.

\bibitem[Zhang et~al.(2024)Zhang, Xiao, Tang, Ma, Zou, Ning, Hu, and
  Zhang]{zhang2024token}
Evelyn Zhang, Bang Xiao, Jiayi Tang, Qianli Ma, Chang Zou, Xuefei Ning, Xuming
  Hu, and Linfeng Zhang.
\newblock Token pruning for caching better: 9 times acceleration on stable
  diffusion for free.
\newblock \emph{arXiv preprint arXiv:2501.00375}, 2024.

\bibitem[Zhang et~al.(2026)Zhang, Long, Li, Qiu, Liu, Yao, and
  Mei]{zhang2026incontext}
Zhongwei Zhang, Fuchen Long, Wei Li, Zhaofan Qiu, Wu Liu, Ting Yao, and Tao
  Mei.
\newblock In-context generation with regional constraints for instructional
  video editing.
\newblock In \emph{Forty-third International Conference on Machine Learning},
  2026.

\bibitem[Zhao et~al.(2025{\natexlab{a}})Zhao, Fang, Huang, Liu, Wan,
  Soedarmadji, Li, Lin, Dai, Yan, et~al.]{zhao2024vidit}
Tianchen Zhao, Tongcheng Fang, Haofeng Huang, Enshu Liu, Rui Wan, Widyadewi
  Soedarmadji, Shiyao Li, Zinan Lin, Guohao Dai, Shengen Yan, et~al.
\newblock {ViDiT-Q}: Efficient and accurate quantization of diffusion
  transformers for image and video generation.
\newblock In \emph{International Conference on Learning Representations},
  2025{\natexlab{a}}.

\bibitem[Zhao et~al.(2025{\natexlab{b}})Zhao, Jin, Wang, and You]{zhao2025real}
Xuanlei Zhao, Xiaolong Jin, Kai Wang, and Yang You.
\newblock Real-time video generation with pyramid attention broadcast.
\newblock In \emph{International Conference on Learning Representations}, pages
  3296--3319, 2025{\natexlab{b}}.

\bibitem[Zhou et~al.(2025)Zhou, Liang, Chen, Feng, Chen, Lin, Ding, Tan, Zhao,
  and Bai]{zhou2025easycache}
Xin Zhou, Dingkang Liang, Kaijin Chen, Tianrui Feng, Xiwu Chen, Hongkai Lin,
  Yikang Ding, Feiyang Tan, Hengshuang Zhao, and Xiang Bai.
\newblock Less is enough: Training-free video diffusion acceleration via
  runtime-adaptive caching.
\newblock \emph{arXiv preprint arXiv:2507.02860}, 2025.

\end{thebibliography}
}

\clearpage

\addtocontents{toc}{\protect\setcounter{tocdepth}{2}}
\appendix
\raggedbottom
\renewcommand{\cc}[1]{{\color{red}#1}}
\pdfstringdefDisableCommands{\def\cc#1{#1}}
\makeatletter
\setlength{\@dblfptop}{0pt}
\setlength{\@dblfpsep}{18pt}
\makeatother

\begingroup
\renewcommand{\contentsname}{Outline}
\setcounter{tocdepth}{2}
\makeatletter
\renewcommand{\section}{\@startsection{section}{1}{\z@}{-1ex plus -0.5ex minus -.2ex}{0.8ex}{\large\bf}}
\makeatother
\small
\tableofcontents
\endgroup

\section{Additional results}
\label{sec:suppl-main-results}

\subsection{ReCo-Bench results, FLOPs, and runtime}
\label{sec:suppl-full-metrics}
\label{sec:suppl-pareto}

\Cref{tab:psnr-ssim-alt} expands the main paper's ReCo-Bench results with measured wall-clock speedups, PSNR and SSIM, and results for standalone editing baselines, HetCache and VidToMe. Quality metrics use the same 100 videos per editor as in the main paper. PSNR and SSIM measure frame-wise similarity to the corresponding vanilla output. The acceleration regimes group settings primarily by FLOPs speedup ($1/C$), which provides a hardware-independent measure of computational efficiency. Settings with similar FLOPs speedups can yield different wall-clock speedups  because runtime also depends on system and implementation overheads, such as token gathering and role-based cache management.
Compared with wall-clock runtime, FLOPs therefore provide a more reliable measure of computational cost across different execution environments. Lower FLOPs directly reduce the amount of arithmetic performed during inference, which can translate into substantial runtime gains and lower energy consumption.

The quality gains are most consistent at tighter compute budgets. In the aggressive regime, role-aware EasyCache on ReCo improves all five quality metrics, including VQA from 4.77 to 6.65 and SSIM from 0.668 to 0.807. The FLOPs speedups are $5.03\times$ for naive EasyCache and $5.23\times$ for the role-aware variant. Their measured wall-clock speedups are $5.10\times$ and $4.16\times$, respectively. The role-aware variants also substantially improve quality over standalone editing baselines, HetCache and VidToMe. VidToMe is evaluated only in the standard regime because its self-attention token merging cannot reach the more aggressive speedups considered here.

\begin{figure*}[t]
  \centering
  \includegraphics[width=0.95\textwidth]{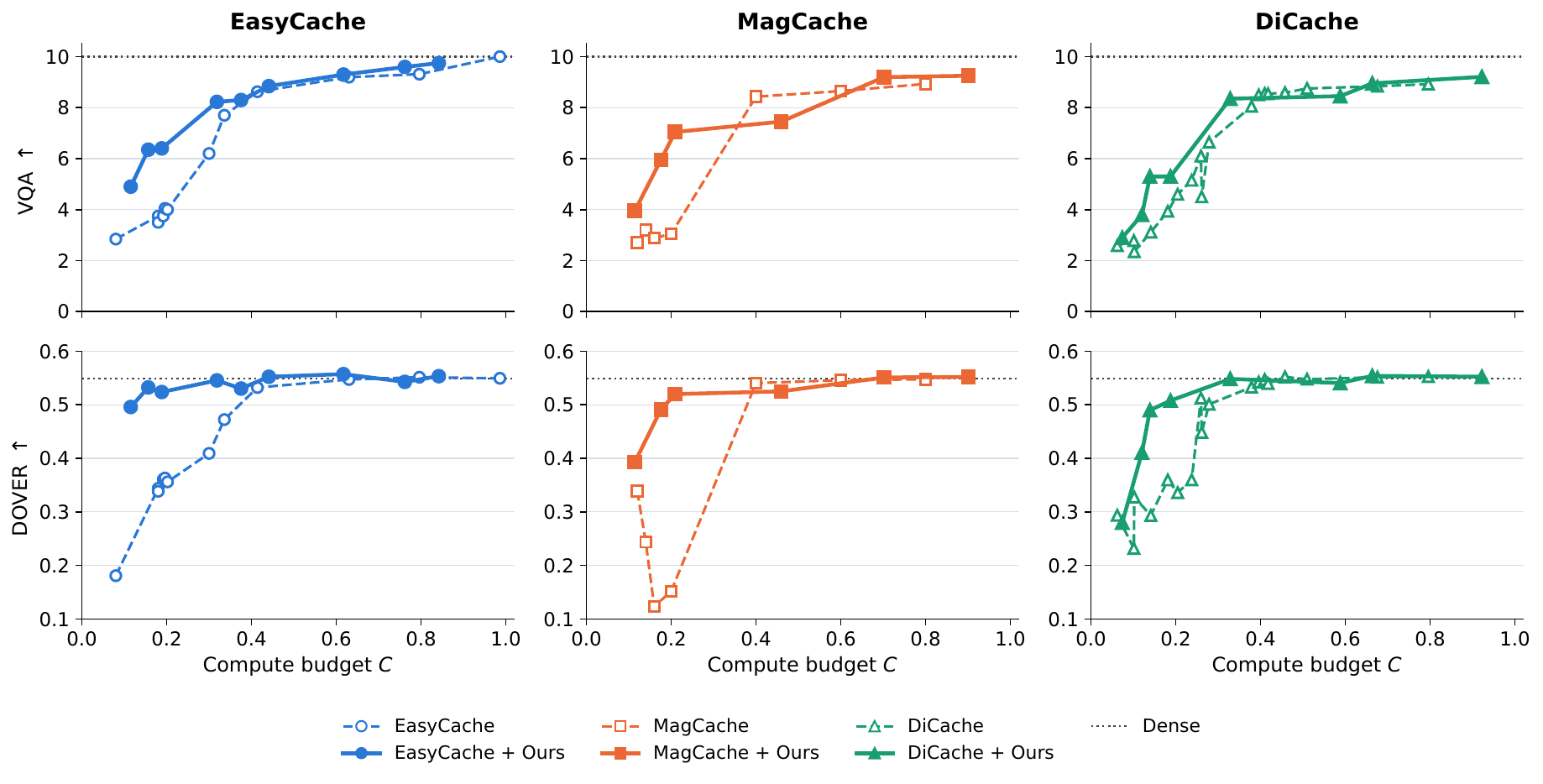}
  \caption{\textbf{Role-aware acceleration improves ReCo quality at comparable FLOPs budgets, especially below $C=0.4$.} Each column compares one caching baseline (EasyCache, MagCache, or DiCache) with its role-aware variant, plotting VQA (top) and DOVER (bottom) against the compute budget $C$.}
  \label{fig:main-pareto}
\end{figure*}

\begin{figure*}[t]
  \centering
  \IfFileExists{figs/code/main_figure/main_pareto/output/wallclock_five.pdf}{%
    \includegraphics[width=0.95\textwidth]{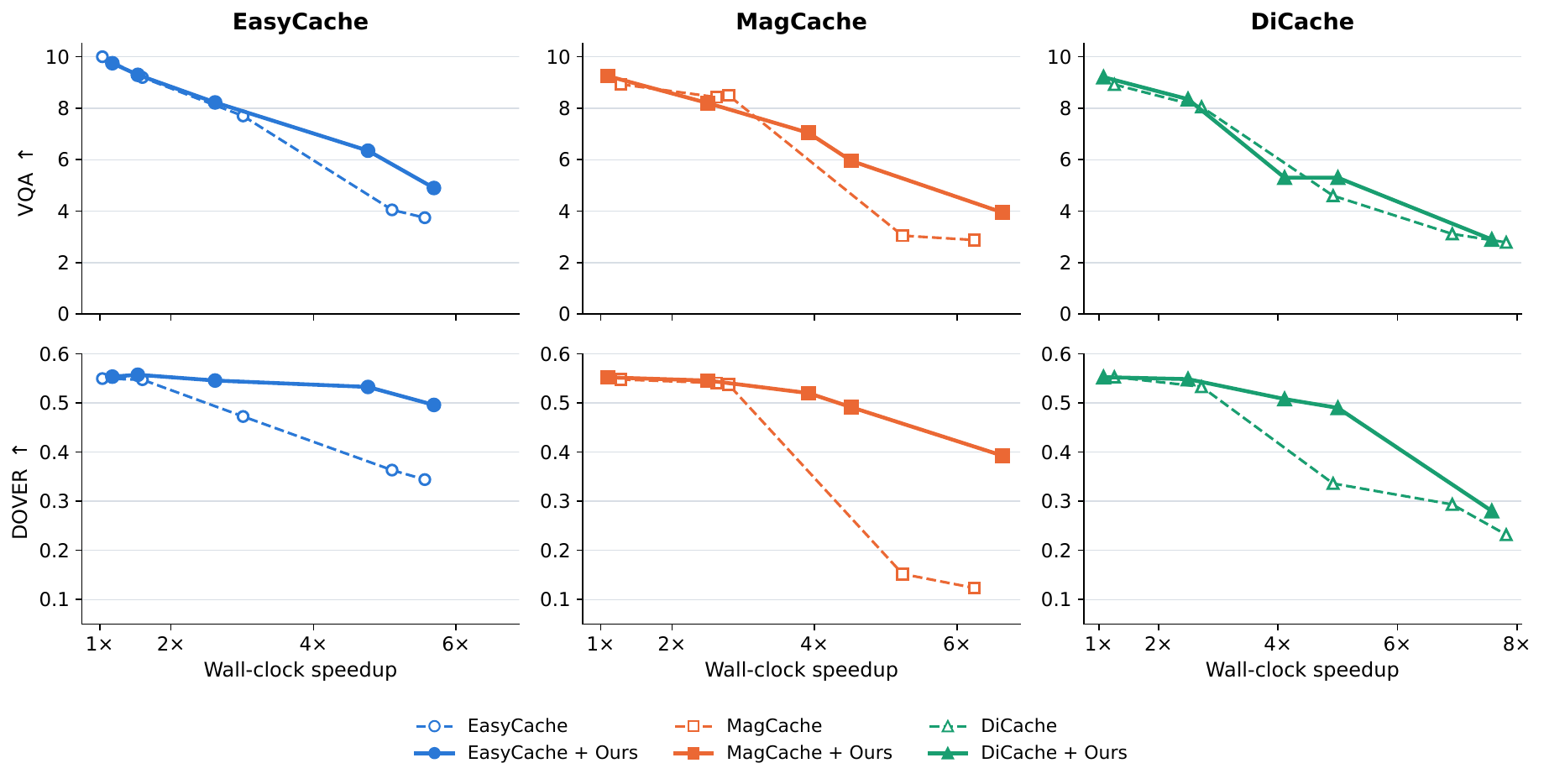}
    \caption{\textbf{ReCo quality at comparable measured denoising speedups on an NVIDIA B300.} Each curve shows five evaluated policies. Dashed lines show naive caching settings and solid lines show role-aware policies from budget-aware search. For each policy, speedup is the total dense denoising time divided by the total policy denoising time.}
  }{%
    \includegraphics[width=0.95\textwidth]{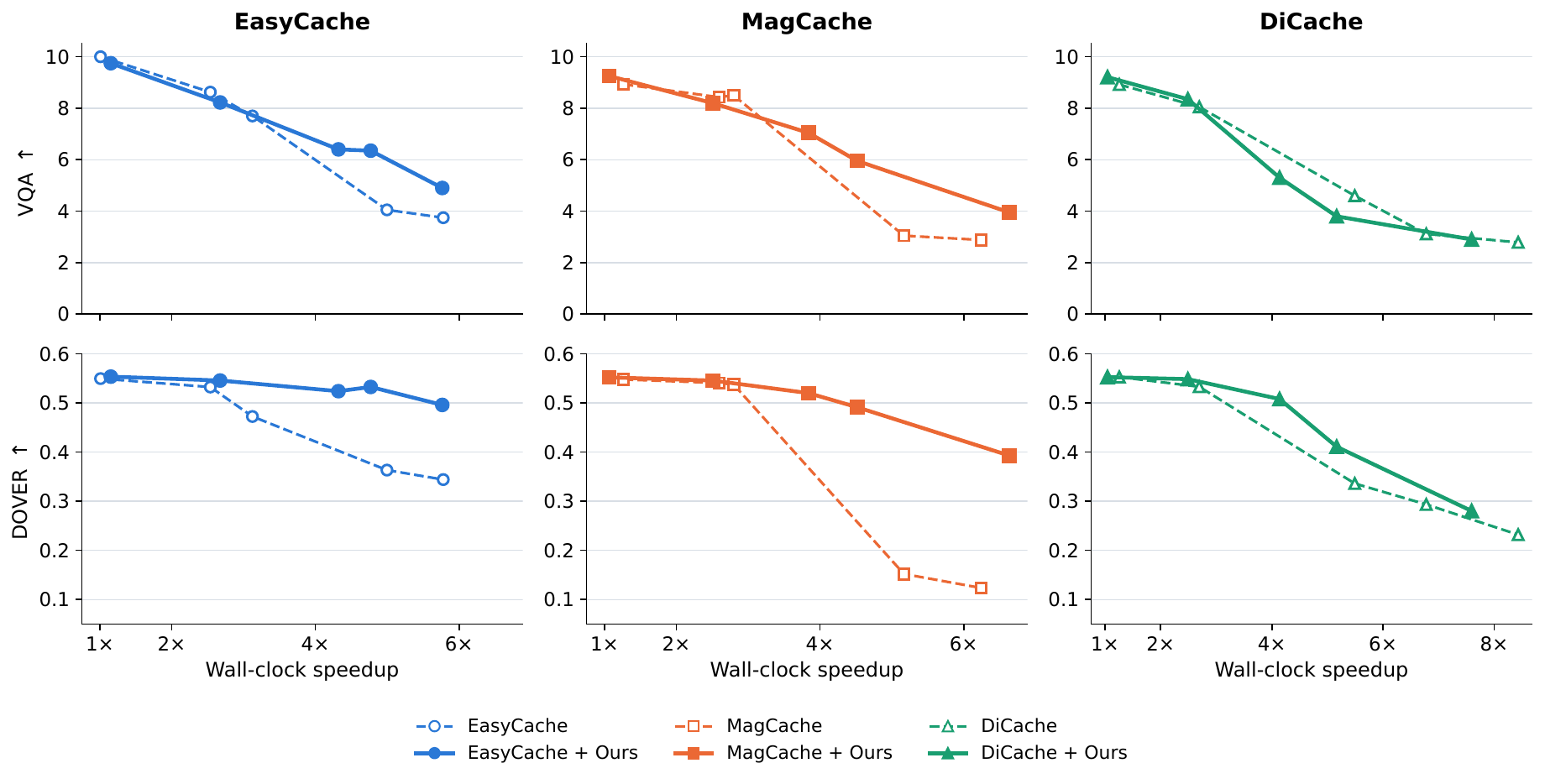}
    \caption{\textbf{ReCo quality at comparable measured wall-clock speedups on an NVIDIA B300.} The perceptual quality gains carry over across all three caching families at several comparable speedups, with the clearest VQA gains for EasyCache and MagCache. Each curve shows five evaluated policies. EasyCache and MagCache use pairs selected by speedup across the shared range. Additional naive settings reached $12.39\times$ and $8.58\times$, respectively, beyond the plotted role-aware ranges. Dashed lines show naive caching and solid lines show role-aware policies from budget-aware search. Speedup uses the summed denoising times on the same three addition edits for every policy and its dense reference, after warm-up on an NVIDIA B300. VQA and DOVER use all 20 ReCo-Bench edits (five per task).}
  }
  \label{fig:wallclock-tradeoff}
\end{figure*}

To compare quality across a broader range of computing points, we sweep policies for each caching family on ReCo. \Cref{fig:main-pareto} shows VQA and DOVER at comparable FLOPs budgets. Role-aware policies improve the quality--compute trade-off for EasyCache, MagCache, and DiCache, with the clearest gains below $C=0.4$. \Cref{fig:wallclock-tradeoff} compares quality at comparable measured Wall-clock speedups on an NVIDIA B300. All our three role-aware variants also achieve higher quality at several operating points within their shared wall-clock speedup ranges, with especially clear gains for EasyCache and MagCache at higher speedups.
Together, the curves show that role-aware acceleration delivers higher quality across a broad range of FLOPs budgets and at several comparable wall-clock speedups.

\begin{table*}[t]
  \centering
  \small
  \setlength{\tabcolsep}{1pt}
  \definecolor{tableStandard}{RGB}{153,204,153}
\definecolor{tableAggressive}{RGB}{255,171,102}
\definecolor{tableExtreme}{RGB}{230,153,153}
\newcommand{\tableRuleFill}[2]{%
  \noalign{\begingroup\color{#1}%
    \hrule height\dimexpr#2\relax
    \kern-\dimexpr#2\relax
  \endgroup}%
}
\newcommand{\tablePairRule}[2]{%
  \tableRuleFill{#1!10}{\aboverulesep+\cmidrulewidth+\belowrulesep}%
  \cmidrule(lr){2-#2}%
}
\newcommand{\tableSectionRule}[2]{%
  \noalign{%
    {\color{#1}\hrule height\aboverulesep}%
    {\color{black}\hrule height\lightrulewidth}%
    {\color{#2}\hrule height\belowrulesep}%
  }%
}

  \caption{\textbf{Role-aware variants deliver their clearest quality gains at tight compute budgets.} Complete results on ReCo-Bench at standard, aggressive, and extreme acceleration levels, including the settings in Table 1 of the main paper and the standalone HetCache and VidToMe baselines. FLOPs speedup is $1/C$; wall-clock speedup measures actual runtime. Within each baseline--ours pair, \textbf{bold} marks the better quality score; $\dagger$ marks the best result for each editor within each acceleration regime.}
  \label{tab:psnr-ssim-alt}
  \resizebox{\textwidth}{!}{%
    \begin{tabular}{c l ccccccc @{\hspace{5pt}} ccccccc @{\hspace{5pt}} ccccccc}
\toprule
 &  & \multicolumn{7}{c}{ReCo} & \multicolumn{7}{c}{VideoCoF} & \multicolumn{7}{c}{Bernini-R} \\
\cmidrule(lr){3-9}
\cmidrule(lr){10-16}
\cmidrule(lr){17-23}
 & Method & Speedup$\uparrow$ & \shortstack{Wall-clock\\speedup$\uparrow$} & VQA$\uparrow$ & DOVER$\uparrow$ & LPIPS$\downarrow$ & PSNR$\uparrow$ & SSIM$\uparrow$ & Speedup$\uparrow$ & \shortstack{Wall-clock\\speedup$\uparrow$} & VQA$\uparrow$ & DOVER$\uparrow$ & LPIPS$\downarrow$ & PSNR$\uparrow$ & SSIM$\uparrow$ & Speedup$\uparrow$ & \shortstack{Wall-clock\\speedup$\uparrow$} & VQA$\uparrow$ & DOVER$\uparrow$ & LPIPS$\downarrow$ & PSNR$\uparrow$ & SSIM$\uparrow$ \\
\midrule
 & Vanilla & $1.00\times$ & $1.00\times$ & - & 0.488 & 0.000 & $\infty$ & 1.000 & $1.00\times$ & $1.00\times$ & - & 0.622 & 0.000 & $\infty$ & 1.000 & $1.00\times$ & $1.00\times$ & - & 0.631 & 0.000 & $\infty$ & 1.000 \\
\tableSectionRule{white}{tableStandard!10}
\rowcolor{tableStandard!10} \cellcolor{tableStandard!10} & HetCache & $1.56\times$ & $1.51\times$ & 4.81 & 0.377 & 0.298 & 18.31 & 0.720 & $2.64\times$ & $2.58\times$ & 4.98 & 0.596 & 0.140 & 21.98 & 0.856 & $2.75\times$ & $2.59\times$ & 5.95 & 0.630 & 0.160 & 22.20 & 0.837 \\
\rowcolor{tableStandard!10} \cellcolor{tableStandard!10} & VidToMe & $3.60\times$ & $1.41\times$ & 1.25 & 0.067 & 0.710 & 13.12 & 0.360 & $1.94\times$ & $1.27\times$ & 1.01 & 0.015 & 0.788 & 8.09 & 0.059 & $3.82\times$ & $1.32\times$ & 1.03 & 0.109 & 0.726 & 12.02 & 0.300 \\
\tablePairRule{tableStandard}{23}
\rowcolor{tableStandard!10} \cellcolor{tableStandard!10} & EasyCache & $2.98\times$ & $3.01\times$ & 7.66 & 0.397 & 0.146 & 25.61 & 0.867 & $2.71\times$ & $2.49\times$ & \textbf{8.50}$^{\dagger}$ & 0.613 & \textbf{0.054}$^{\dagger}$ & \textbf{31.25}$^{\dagger}$ & \textbf{0.938}$^{\dagger}$ & $3.00\times$ & $2.95\times$ & 8.22 & 0.637 & 0.081 & 27.63 & 0.904 \\
\rowcolor{tableStandard!40} \cellcolor{tableStandard!10} & \quad + Ours & $3.11\times$ & $2.58\times$ & \textbf{8.17} & \textbf{0.488}$^{\dagger}$ & \textbf{0.108} & \textbf{25.68} & \textbf{0.878} & $2.94\times$ & $2.90\times$ & 8.17 & \textbf{0.627}$^{\dagger}$ & 0.058 & 30.36 & 0.932 & $2.70\times$ & $2.54\times$ & \textbf{8.27} & \textbf{0.649} & \textbf{0.062}$^{\dagger}$ & \textbf{29.59}$^{\dagger}$ & \textbf{0.924}$^{\dagger}$ \\
\tablePairRule{tableStandard}{23}
\rowcolor{tableStandard!10} \cellcolor{tableStandard!10} & MagCache & $2.50\times$ & $2.50\times$ & \textbf{8.83}$^{\dagger}$ & 0.479 & \textbf{0.068}$^{\dagger}$ & \textbf{30.48}$^{\dagger}$ & \textbf{0.930}$^{\dagger}$ & $3.12\times$ & $3.11\times$ & \textbf{8.20} & 0.609 & 0.065 & 30.21 & 0.923 & $2.78\times$ & $2.73\times$ & 8.28 & 0.635 & \textbf{0.076} & \textbf{28.79} & \textbf{0.909} \\
\rowcolor{tableStandard!40} \cellcolor{tableStandard!10} & \quad + Ours & $2.62\times$ & $2.49\times$ & 8.53 & \textbf{0.486} & 0.075 & 29.03 & 0.919 & $3.12\times$ & $3.16\times$ & 8.19 & \textbf{0.615} & \textbf{0.061} & \textbf{30.33} & \textbf{0.931} & $3.23\times$ & $2.72\times$ & \textbf{8.34}$^{\dagger}$ & \textbf{0.640} & 0.106 & 26.23 & 0.865 \\
\tablePairRule{tableStandard}{23}
\rowcolor{tableStandard!10} \cellcolor{tableStandard!10} & DiCache & $2.64\times$ & $2.59\times$ & \textbf{8.24} & 0.474 & \textbf{0.093} & \textbf{28.27} & \textbf{0.907} & $2.78\times$ & $2.70\times$ & \textbf{7.81} & \textbf{0.613} & \textbf{0.061} & \textbf{30.17} & \textbf{0.932} & $2.70\times$ & $2.66\times$ & \textbf{8.06} & 0.639 & \textbf{0.068} & \textbf{29.12} & \textbf{0.917} \\
\rowcolor{tableStandard!40} \cellcolor{tableStandard!10}\multirow[c]{-8}{*}[\dimexpr(2\aboverulesep+4\belowrulesep+3\cmidrulewidth)/2\relax]{\rotatebox[origin=c]{90}{\shortstack{\textit{Standard: $\approx3\times$}}}} & \quad + Ours & $3.07\times$ & $2.52\times$ & 8.09 & \textbf{0.479} & 0.104 & 26.19 & 0.884 & $2.87\times$ & $2.59\times$ & 7.16 & \textbf{0.613} & 0.118 & 24.87 & 0.867 & $2.97\times$ & $2.44\times$ & 7.91 & \textbf{0.652}$^{\dagger}$ & 0.119 & 25.11 & 0.839 \\
\tableSectionRule{tableStandard!10}{tableAggressive!10}
\rowcolor{tableAggressive!10} \cellcolor{tableAggressive!10} & HetCache & $5.79\times$ & $5.46\times$ & 2.72 & 0.193 & 0.465 & 15.75 & 0.604 & $4.15\times$ & $4.02\times$ & 4.14 & 0.584 & 0.168 & 20.68 & 0.828 & $5.49\times$ & $5.02\times$ & 3.94 & 0.593 & 0.242 & 19.47 & 0.755 \\
\tablePairRule{tableAggressive}{23}
\rowcolor{tableAggressive!10} \cellcolor{tableAggressive!10} & EasyCache & $5.03\times$ & $5.10\times$ & 4.77 & 0.290 & 0.346 & 18.14 & 0.668 & $4.89\times$ & $4.81\times$ & \textbf{6.44}$^{\dagger}$ & 0.579 & \textbf{0.107}$^{\dagger}$ & \textbf{25.83}$^{\dagger}$ & \textbf{0.886}$^{\dagger}$ & $4.73\times$ & $4.57\times$ & 6.52 & 0.623 & \textbf{0.135}$^{\dagger}$ & \textbf{24.36}$^{\dagger}$ & \textbf{0.855}$^{\dagger}$ \\
\rowcolor{tableAggressive!40} \cellcolor{tableAggressive!10} & \quad + Ours & $5.23\times$ & $4.16\times$ & \textbf{6.65}$^{\dagger}$ & \textbf{0.454}$^{\dagger}$ & \textbf{0.180}$^{\dagger}$ & \textbf{22.96}$^{\dagger}$ & \textbf{0.807}$^{\dagger}$ & $5.53\times$ & $5.45\times$ & 5.88 & \textbf{0.603} & 0.121 & 25.12 & 0.865 & $5.15\times$ & $3.82\times$ & \textbf{7.12}$^{\dagger}$ & \textbf{0.676} & 0.186 & 21.66 & 0.743 \\
\tablePairRule{tableAggressive}{23}
\rowcolor{tableAggressive!10} \cellcolor{tableAggressive!10} & MagCache & $5.00\times$ & $4.98\times$ & 3.23 & 0.097 & 0.485 & 16.70 & 0.523 & $5.00\times$ & $4.95\times$ & 4.08 & 0.407 & 0.261 & 20.00 & 0.753 & $4.55\times$ & $4.44\times$ & 5.45 & 0.613 & 0.215 & 19.93 & 0.761 \\
\rowcolor{tableAggressive!40} \cellcolor{tableAggressive!10} & \quad + Ours & $5.69\times$ & $4.48\times$ & \textbf{5.86} & \textbf{0.430} & \textbf{0.235} & \textbf{20.60} & \textbf{0.745} & $5.50\times$ & $4.87\times$ & \textbf{6.06} & \textbf{0.588} & \textbf{0.147} & \textbf{23.28} & \textbf{0.839} & $4.73\times$ & $3.65\times$ & \textbf{7.02} & \textbf{0.651} & \textbf{0.152} & \textbf{23.26} & \textbf{0.807} \\
\tablePairRule{tableAggressive}{23}
\rowcolor{tableAggressive!10} \cellcolor{tableAggressive!10} & DiCache & $4.77\times$ & $4.68\times$ & 4.78 & 0.294 & 0.303 & \textbf{20.48} & 0.702 & $4.73\times$ & $4.71\times$ & 5.15 & 0.454 & 0.182 & 24.06 & 0.812 & $4.69\times$ & $4.54\times$ & 5.06 & 0.444 & 0.244 & \textbf{21.40} & \textbf{0.731} \\
\rowcolor{tableAggressive!40} \cellcolor{tableAggressive!10}\multirow[c]{-7}{*}[\dimexpr(2\aboverulesep+4\belowrulesep+3\cmidrulewidth)/2\relax]{\rotatebox[origin=c]{90}{\shortstack{\textit{Aggressive: $\approx5\times$}}}} & \quad + Ours & $5.33\times$ & $4.07\times$ & \textbf{5.72} & \textbf{0.446} & \textbf{0.229} & 20.05 & \textbf{0.762} & $5.14\times$ & $5.10\times$ & \textbf{5.46} & \textbf{0.607}$^{\dagger}$ & \textbf{0.119} & \textbf{25.07} & \textbf{0.877} & $5.01\times$ & $3.82\times$ & \textbf{6.56} & \textbf{0.677}$^{\dagger}$ & \textbf{0.217} & 20.71 & 0.698 \\
\tableSectionRule{tableAggressive!10}{tableExtreme!10}
\rowcolor{tableExtreme!10} \cellcolor{tableExtreme!10} & HetCache & $10.22\times$ & $9.55\times$ & 2.82 & 0.220 & 0.464 & 15.19 & 0.582 & $9.66\times$ & $9.23\times$ & 3.64 & 0.524 & 0.208 & 19.35 & 0.781 & $7.80\times$ & $6.98\times$ & 3.62 & 0.576 & 0.254 & 19.17 & 0.737 \\
\tablePairRule{tableExtreme}{23}
\rowcolor{tableExtreme!10} \cellcolor{tableExtreme!10} & EasyCache & $5.31\times$ & $5.33\times$ & 4.30 & 0.305 & 0.378 & 17.07 & 0.645 & $8.33\times$ & $8.14\times$ & \textbf{4.33} & 0.433 & \textbf{0.217} & \textbf{21.98} & \textbf{0.784} & $8.33\times$ & $7.87\times$ & 4.08 & 0.423 & 0.281 & 20.12 & 0.709 \\
\rowcolor{tableExtreme!40} \cellcolor{tableExtreme!10} & \quad + Ours & $8.58\times$ & $5.58\times$ & \textbf{5.14}$^{\dagger}$ & \textbf{0.448}$^{\dagger}$ & \textbf{0.317}$^{\dagger}$ & \textbf{18.31}$^{\dagger}$ & \textbf{0.666}$^{\dagger}$ & $8.51\times$ & $7.06\times$ & 3.48 & \textbf{0.451} & 0.278 & 19.89 & 0.695 & $8.09\times$ & $5.83\times$ & \textbf{5.90}$^{\dagger}$ & \textbf{0.664}$^{\dagger}$ & \textbf{0.205}$^{\dagger}$ & \textbf{21.03} & \textbf{0.740} \\
\tablePairRule{tableExtreme}{23}
\rowcolor{tableExtreme!10} \cellcolor{tableExtreme!10} & MagCache & $8.33\times$ & $8.27\times$ & 2.79 & 0.221 & 0.453 & \textbf{16.46} & \textbf{0.624} & $8.33\times$ & $8.15\times$ & 4.65 & 0.531 & 0.176 & 21.42 & \textbf{0.817} & $8.33\times$ & $7.84\times$ & 5.15 & 0.542 & \textbf{0.218} & \textbf{21.19}$^{\dagger}$ & \textbf{0.778}$^{\dagger}$ \\
\rowcolor{tableExtreme!40} \cellcolor{tableExtreme!10} & {\quad + Ours} & $8.76\times$ & $6.64\times$ & \textbf{4.18} & \textbf{0.350} & \textbf{0.372} & 16.36 & 0.622 & $9.25\times$ & $8.59\times$ & \textbf{5.53}$^{\dagger}$ & \textbf{0.555} & \textbf{0.173} & \textbf{22.10} & 0.802 & $9.27\times$ & $7.18\times$ & \textbf{5.30} & \textbf{0.608} & 0.238 & 20.89 & 0.715 \\
\tablePairRule{tableExtreme}{23}
\rowcolor{tableExtreme!10} \cellcolor{tableExtreme!10} & DiCache & $7.08\times$ & $6.58\times$ & 3.50 & 0.229 & 0.424 & 15.77 & 0.592 & $7.63\times$ & $7.47\times$ & 4.30 & 0.434 & 0.217 & 21.98 & 0.784 & $10.32\times$ & $9.58\times$ & 3.58 & 0.448 & 0.291 & 18.62 & \textbf{0.699} \\
\rowcolor{tableExtreme!40} \cellcolor{tableExtreme!10}\multirow[c]{-7}{*}[\dimexpr(2\aboverulesep+4\belowrulesep+3\cmidrulewidth)/2\relax]{\rotatebox[origin=c]{90}{\shortstack{\textit{Extreme: $\approx10\times$}}}} & \quad + Ours & $8.31\times$ & $5.12\times$ & \textbf{3.80} & \textbf{0.340} & \textbf{0.373} & \textbf{17.57} & \textbf{0.639} & $8.67\times$ & $8.44\times$ & \textbf{4.98} & \textbf{0.594}$^{\dagger}$ & \textbf{0.153}$^{\dagger}$ & \textbf{23.03}$^{\dagger}$ & \textbf{0.835}$^{\dagger}$ & $9.14\times$ & $6.99\times$ & \textbf{4.95} & \textbf{0.646} & \textbf{0.268} & \textbf{19.76} & 0.658 \\
\tableRuleFill{tableExtreme!10}{\aboverulesep}
\bottomrule
\end{tabular}%
  }
\end{table*}

\subsection{Transfer to OpenVE-Bench}
\label{sec:suppl-openve}
\Cref{tab:main-openve} evaluates accelerated policies on 50 OpenVE-Bench videos, sharing the same policies and settings used in \cref{tab:psnr-ssim-alt}. The evaluation covers five edit categories with ten videos each: object addition, removal, replacement, global style, and background change. Each accelerated output is compared with the reference output from the vanilla editing model.

The gains transfer directly to OpenVE-Bench. Under aggressive acceleration, our variants generally improve both VQA and DOVER scores across different settings. On ReCo, our role-aware EasyCache improves VQA from 5.04 to 7.18 and reduces LPIPS from 0.266 to 0.143 at comparable FLOPs speedups ($5.03\times$ vs. $5.23\times$).

\begin{table*}[t]
  \centering
  \small
  \setlength{\tabcolsep}{4pt}
  \definecolor{tableStandard}{RGB}{153,204,153}
\definecolor{tableAggressive}{RGB}{255,171,102}
\definecolor{tableExtreme}{RGB}{230,153,153}
\newcommand{\tableRuleFill}[2]{%
  \noalign{\begingroup\color{#1}%
    \hrule height\dimexpr#2\relax
    \kern-\dimexpr#2\relax
  \endgroup}%
}
\newcommand{\tablePairRule}[2]{%
  \tableRuleFill{#1!10}{\aboverulesep+\cmidrulewidth+\belowrulesep}%
  \cmidrule(lr){2-#2}%
}
\newcommand{\tableSectionRule}[2]{%
  \noalign{%
    {\color{#1}\hrule height\aboverulesep}%
    {\color{black}\hrule height\lightrulewidth}%
    {\color{#2}\hrule height\belowrulesep}%
  }%
}

  \caption{\textbf{Role-aware policies carry their quality gains over to OpenVE-Bench.} Results at standard, aggressive, and extreme acceleration levels. Within each baseline–ours pair, \textbf{bold} marks the better quality score; $\dagger$ marks the best result for each editing model within each acceleration regime.}
  \label{tab:main-openve}
  \resizebox{\textwidth}{!}{%
    \begin{tabular}{c l cccc cccc cccc}
\toprule
 &  & \multicolumn{4}{c}{ReCo} & \multicolumn{4}{c}{VideoCoF} & \multicolumn{4}{c}{Bernini-R} \\
\cmidrule(lr){3-6}
\cmidrule(lr){7-10}
\cmidrule(lr){11-14}
 & Method & Speedup$\uparrow$ & VQA$\uparrow$ & DOVER$\uparrow$ & LPIPS$\downarrow$ & Speedup$\uparrow$ & VQA$\uparrow$ & DOVER$\uparrow$ & LPIPS$\downarrow$ & Speedup$\uparrow$ & VQA$\uparrow$ & DOVER$\uparrow$ & LPIPS$\downarrow$ \\
\midrule
 & Vanilla & $1.00\times$ & - & 0.492 & 0.000 & $1.00\times$ & - & 0.540 & 0.000 & $1.00\times$ & - & 0.587 & 0.000 \\
\tableSectionRule{white}{tableStandard!10}
\rowcolor{tableStandard!10} \cellcolor{tableStandard!10} & HetCache & $1.56\times$ & 4.97 & 0.372 & 0.269 & $2.64\times$ & 4.69 & 0.524 & 0.191 & $2.75\times$ & 5.76 & 0.575 & 0.178 \\
\tablePairRule{tableStandard}{14}
\rowcolor{tableStandard!10} \cellcolor{tableStandard!10} & EasyCache & $2.98\times$ & 7.86 & 0.401 & 0.121 & $2.71\times$ & \textbf{8.64}$^{\dagger}$ & 0.528 & \textbf{0.055}$^{\dagger}$ & $3.00\times$ & 7.65 & 0.582 & 0.092 \\
\rowcolor{tableStandard!40} \cellcolor{tableStandard!10} & \quad + Ours & $3.11\times$ & \textbf{8.31} & \textbf{0.496}$^{\dagger}$ & \textbf{0.090} & $2.94\times$ & 8.53 & \textbf{0.545}$^{\dagger}$ & 0.059 & $2.70\times$ & \textbf{7.82} & \textbf{0.599} & \textbf{0.075}$^{\dagger}$ \\
\tablePairRule{tableStandard}{14}
\rowcolor{tableStandard!10} \cellcolor{tableStandard!10} & MagCache & $2.50\times$ & \textbf{8.56}$^{\dagger}$ & 0.490 & \textbf{0.054}$^{\dagger}$ & $3.12\times$ & \textbf{8.53} & 0.525 & 0.066 & $2.78\times$ & \textbf{7.89}$^{\dagger}$ & \textbf{0.584} & \textbf{0.088} \\
\rowcolor{tableStandard!40} \cellcolor{tableStandard!10} & \quad + Ours & $2.62\times$ & 8.40 & \textbf{0.496}$^{\dagger}$ & 0.068 & $3.12\times$ & 8.52 & \textbf{0.528} & \textbf{0.064} & $3.23\times$ & 7.68 & 0.581 & 0.112 \\
\tablePairRule{tableStandard}{14}
\rowcolor{tableStandard!10} \cellcolor{tableStandard!10} & DiCache & $2.64\times$ & \textbf{8.48} & 0.488 & \textbf{0.068} & $2.78\times$ & \textbf{8.31} & \textbf{0.529} & \textbf{0.061} & $2.70\times$ & \textbf{7.78} & 0.584 & \textbf{0.078} \\
\rowcolor{tableStandard!40} \cellcolor{tableStandard!10}\multirow[c]{-7}{*}[\dimexpr(2\aboverulesep+4\belowrulesep+3\cmidrulewidth)/2\relax]{\rotatebox[origin=c]{90}{\shortstack{\textit{Standard: $\approx3\times$}}}} & \quad + Ours & $3.07\times$ & 8.04 & \textbf{0.494} & 0.092 & $2.87\times$ & 7.19 & 0.525 & 0.130 & $2.97\times$ & 7.47 & \textbf{0.605}$^{\dagger}$ & 0.122 \\
\tableSectionRule{tableStandard!10}{tableAggressive!10}
\rowcolor{tableAggressive!10} \cellcolor{tableAggressive!10} & HetCache & $5.79\times$ & 2.94 & 0.206 & 0.388 & $4.15\times$ & 4.06 & 0.501 & 0.218 & $5.49\times$ & 3.67 & 0.539 & 0.253 \\
\tablePairRule{tableAggressive}{14}
\rowcolor{tableAggressive!10} \cellcolor{tableAggressive!10} & EasyCache & $5.03\times$ & 5.04 & 0.290 & 0.266 & $4.89\times$ & \textbf{7.02}$^{\dagger}$ & 0.492 & \textbf{0.120}$^{\dagger}$ & $4.73\times$ & 6.07 & 0.574 & \textbf{0.150}$^{\dagger}$ \\
\rowcolor{tableAggressive!40} \cellcolor{tableAggressive!10} & \quad + Ours & $5.23\times$ & \textbf{7.18}$^{\dagger}$ & \textbf{0.478}$^{\dagger}$ & \textbf{0.143}$^{\dagger}$ & $5.53\times$ & 6.08 & \textbf{0.518}$^{\dagger}$ & 0.130 & $5.15\times$ & \textbf{6.55}$^{\dagger}$ & \textbf{0.619}$^{\dagger}$ & 0.189 \\
\tablePairRule{tableAggressive}{14}
\rowcolor{tableAggressive!10} \cellcolor{tableAggressive!10} & MagCache & $5.00\times$ & 3.26 & 0.095 & 0.429 & $5.00\times$ & 4.06 & 0.328 & 0.278 & $4.55\times$ & 4.72 & 0.537 & 0.239 \\
\rowcolor{tableAggressive!40} \cellcolor{tableAggressive!10} & \quad + Ours & $5.69\times$ & \textbf{5.54} & \textbf{0.444} & \textbf{0.198} & $5.50\times$ & \textbf{5.92} & \textbf{0.494} & \textbf{0.162} & $4.73\times$ & \textbf{6.47} & \textbf{0.588} & \textbf{0.168} \\
\tablePairRule{tableAggressive}{14}
\rowcolor{tableAggressive!10} \cellcolor{tableAggressive!10} & DiCache & $4.77\times$ & 4.82 & 0.302 & 0.265 & $4.73\times$ & 5.72 & 0.370 & 0.183 & $4.69\times$ & 4.58 & 0.368 & 0.266 \\
\rowcolor{tableAggressive!40} \cellcolor{tableAggressive!10}\multirow[c]{-7}{*}[\dimexpr(2\aboverulesep+4\belowrulesep+3\cmidrulewidth)/2\relax]{\rotatebox[origin=c]{90}{\shortstack{\textit{Aggressive: $\approx5\times$}}}} & \quad + Ours & $5.33\times$ & \textbf{6.06} & \textbf{0.472} & \textbf{0.180} & $5.14\times$ & \textbf{5.79} & \textbf{0.513} & \textbf{0.135} & $5.01\times$ & \textbf{5.89} & \textbf{0.605} & \textbf{0.221} \\
\tableSectionRule{tableAggressive!10}{tableExtreme!10}
\rowcolor{tableExtreme!10} \cellcolor{tableExtreme!10} & HetCache & $10.22\times$ & 3.27 & 0.226 & 0.382 & $9.66\times$ & 3.56 & 0.435 & 0.250 & $7.80\times$ & 3.57 & 0.526 & 0.264 \\
\tablePairRule{tableExtreme}{14}
\rowcolor{tableExtreme!10} \cellcolor{tableExtreme!10} & EasyCache & $5.31\times$ & 4.56 & 0.267 & 0.295 & $8.33\times$ & \textbf{4.42} & 0.350 & \textbf{0.235} & $8.33\times$ & 3.77 & 0.375 & 0.292 \\
\rowcolor{tableExtreme!40} \cellcolor{tableExtreme!10} & \quad + Ours & $8.58\times$ & \textbf{5.10}$^{\dagger}$ & \textbf{0.448}$^{\dagger}$ & \textbf{0.291}$^{\dagger}$ & $8.51\times$ & 3.75 & \textbf{0.395} & 0.281 & $8.09\times$ & \textbf{5.11}$^{\dagger}$ & \textbf{0.610}$^{\dagger}$ & \textbf{0.223}$^{\dagger}$ \\
\tablePairRule{tableExtreme}{14}
\rowcolor{tableExtreme!10} \cellcolor{tableExtreme!10} & MagCache & $8.33\times$ & 3.08 & 0.211 & 0.382 & $8.33\times$ & 4.48 & 0.445 & 0.225 & $8.33\times$ & \textbf{4.59} & 0.444 & \textbf{0.243} \\
\rowcolor{tableExtreme!40} \cellcolor{tableExtreme!10} & {\quad + Ours} & $8.76\times$ & \textbf{3.94} & \textbf{0.376} & \textbf{0.295} & $9.25\times$ & \textbf{5.54}$^{\dagger}$ & \textbf{0.472} & \textbf{0.191} & $9.27\times$ & 4.41 & \textbf{0.539} & 0.251 \\
\tablePairRule{tableExtreme}{14}
\rowcolor{tableExtreme!10} \cellcolor{tableExtreme!10} & DiCache & $7.08\times$ & 3.52 & 0.254 & 0.347 & $7.63\times$ & 4.36 & 0.351 & 0.235 & $10.32\times$ & 3.46 & 0.392 & 0.289 \\
\rowcolor{tableExtreme!40} \cellcolor{tableExtreme!10}\multirow[c]{-7}{*}[\dimexpr(2\aboverulesep+4\belowrulesep+3\cmidrulewidth)/2\relax]{\rotatebox[origin=c]{90}{\shortstack{\textit{Extreme: $\approx10\times$}}}} & \quad + Ours & $8.31\times$ & \textbf{4.20} & \textbf{0.354} & \textbf{0.320} & $8.67\times$ & \textbf{5.26} & \textbf{0.497}$^{\dagger}$ & \textbf{0.174}$^{\dagger}$ & $9.14\times$ & \textbf{4.26} & \textbf{0.590} & \textbf{0.285} \\
\tableRuleFill{tableExtreme!10}{\aboverulesep}
\bottomrule
\end{tabular}%
  }
\end{table*}

\begin{figure}[t]
    \centering
    \includegraphics[width=\linewidth]{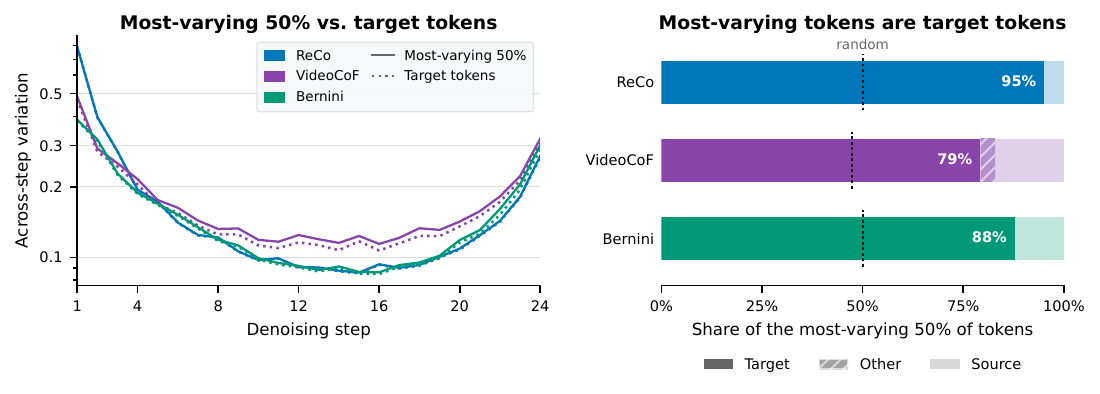}
    \caption{\textbf{Semantic roles identify where feature variation concentrates.} \emph{Left:} across-step relative L1 variation of the most-varying 50\% of tokens (solid) and all target tokens (dotted). \emph{Right:} target tokens make up 79--95\% of the most-varying half. The vertical dotted line on each bar marks the target fraction expected if half the tokens were selected at random (50\% for ReCo and Bernini-R and 47\% for VideoCoF). VideoCoF's \emph{Other} denotes its reasoning frame. The experiment uses 25 denoising steps over 50 video samples.}
    \label{fig:top50-target-share}
\end{figure}

\section{Additional analyses}
\label{sec:suppl-analysis}

\subsection{Measurement protocol}
\label{sec:suppl-protocol}
The analysis in the main paper uses 20 ReCo-Bench videos across four editing tasks: Add, Remove, Replace, and Style. Each editor runs without caching or token reduction for 25 denoising steps.

The settings for each editor are as follows:
\begin{itemize}
    \item \textbf{ReCo.} ReCo uses seed $2025$, sigma shift $5$, CFG scale $5$, BF16 weights, and 81 decoded frames. Its $480{\times}1664$ source--target canvas ($480{\times}832$ per half) is encoded into a $21{\times}60{\times}208$ latent and patchified with $1{\times}2{\times}2$ patches, yielding $65{,}520$ tokens ($32{,}760$ per half).

    \item \textbf{VideoCoF.} VideoCoF uses base seed $2025$, sigma shift $3$, CFG scale $5$, and BF16 weights, sampling 33 frames per source video at $480{\times}832$. Its joint temporal canvas contains 9 source, 1 reasoning, and 9 target latent frames; the resulting $19{\times}60{\times}104$ latent yields $29{,}640$ tokens with the same patchification ($14{,}040$ source, $1{,}560$ reasoning, and $14{,}040$ target).

    \item \textbf{Bernini-R.} Bernini-R uses seed $1$, sigma shift $5$, adaptive projected guidance scale $4$, and 81 frames at $480{\times}832$. Its source and target latents each have dimensions $21{\times}60{\times}104$, yielding $32{,}760$ tokens per stream with the same patchification; the two streams are concatenated into a $65{,}520$-token sequence processed by a shared backbone.
\end{itemize}

\begin{figure}[t]
    \centering
    \includegraphics[width=\linewidth]{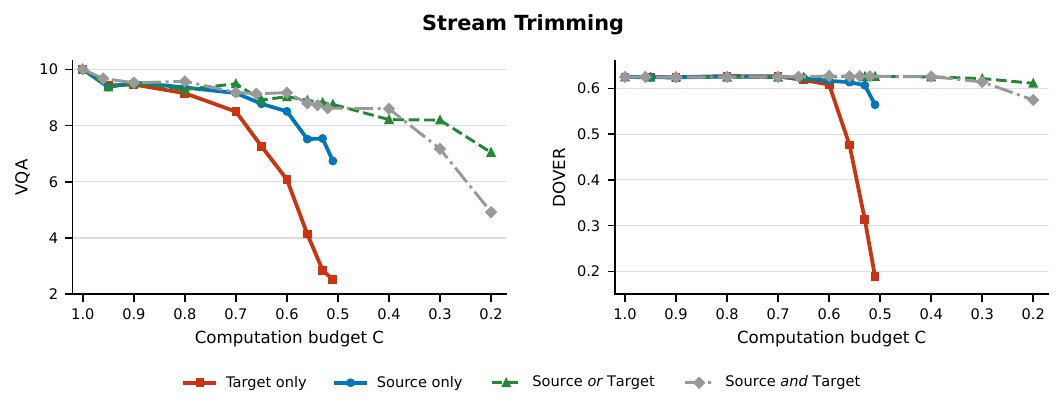}
    \caption{\textbf{Independent stream decisions improve ReCo quality at the tightest budgets.} Source-only, target-only, independent (Source \emph{or} Target), and aligned whole-step (Source \emph{and} Target) skipping over 50 denoising steps and 50 cases. The horizontal axis is the retained stream-evaluation budget described in the text. At the tightest tested budgets, independent skipping delivers higher VQA and DOVER than aligned whole-step skipping.}
    \label{fig:stream-trimming}
\end{figure}

\subsection{Most-varying tokens are target tokens}
\label{sec:suppl-top50}
Average feature variation does not reveal whether the tokens changing most are concentrated in one semantic role. We therefore rank tokens at each denoising transition by the recorded relative L1 change of their self-attention input and inspect the most-varying half. 

\Cref{fig:top50-target-share} uses a 50-video ReCo-Bench analysis cohort with 25 denoising steps. Target tokens account for approximately 79--95\% of the most-varying 50\% of tokens, although their share of the full sequence is only 50\% for ReCo and Bernini-R and 47\% for VideoCoF. This further confirms that semantic roles capture much of the separation revealed by ranking tokens by observed variation, giving us a practical basis for deciding where to reuse features and where to recompute them.

\subsection{Stream trimming}
\label{sec:suppl-stream-trimming}
\Cref{fig:stream-trimming} shows how independent reuse decisions help ReCo maintain quality as the computation budget shrinks. In this analysis, we conduct experiments using MagCache. As shown, source-only caching preserves substantially higher edit fidelity than target-only caching as more denoising steps are skipped. Independent source and target schedules give the largest gains at the tightest budgets. At a retained stream-evaluation budget of about 0.20, independent scheduling raises VQA from 4.92 to 7.04 and DOVER from 0.574 to 0.611 relative to aligned whole-step scheduling. These results suggest that independent reuse scheduling is particularly effective for accelerating video editing models under tight compute budgets.

\subsection{Behaviour of the searched policies}
\label{sec:suppl-policy-behavior}
We analyze how the policies in Table 1 of the main paper allocate computation to source and target tokens at each acceleration level on the same 100 ReCo-Bench cases, with 25 denoising steps. Naive denotes the matching naive caching baseline, which makes one reuse decision per step for the whole sequence, completely agnostic to token roles.

\begin{figure*}[t]
    \centering
    \includegraphics[width=\textwidth]{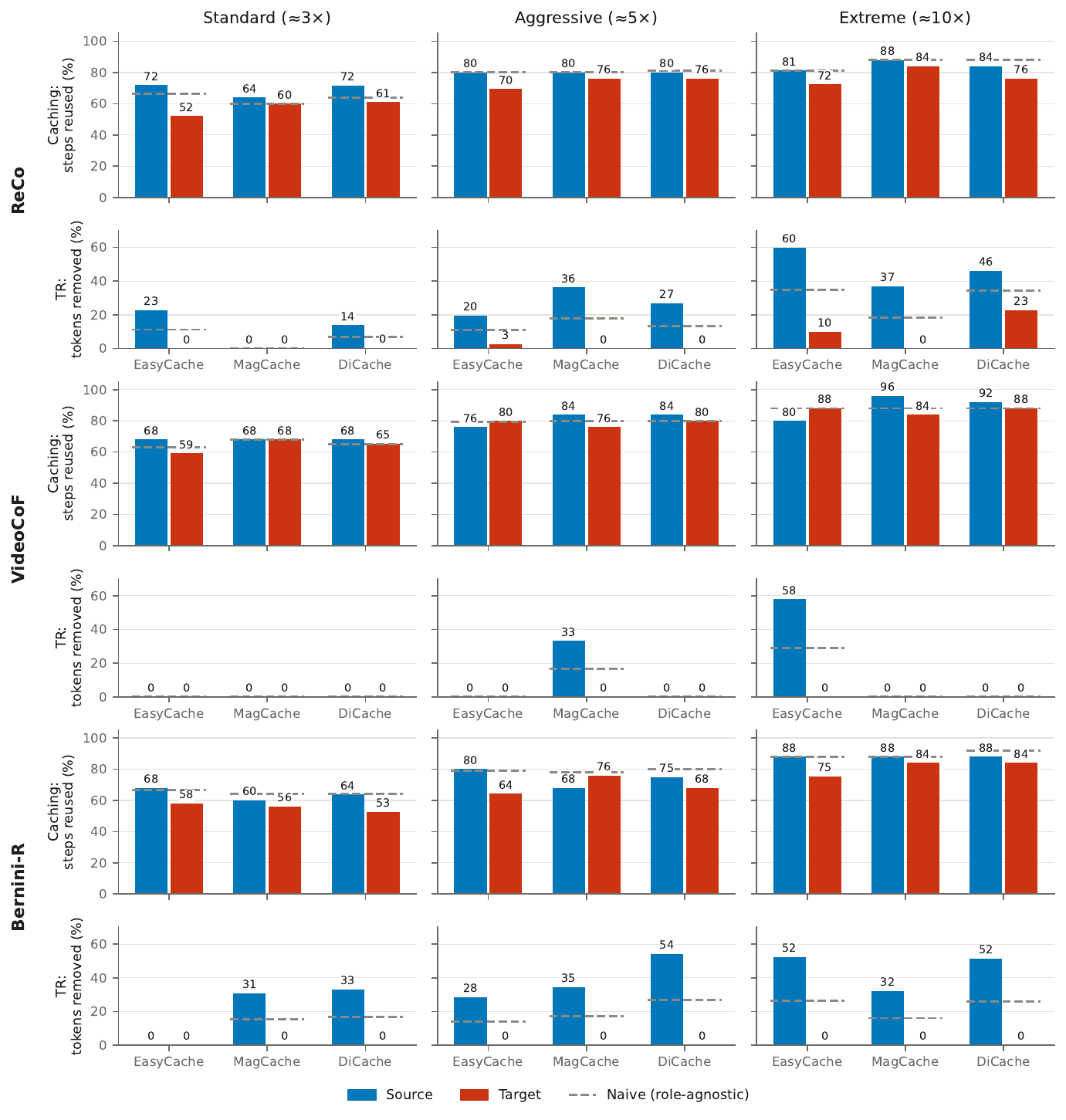}
    \caption{\textbf{Searched policies concentrate reuse and token reduction on the source stream in most settings.}} For each editor, the first row gives the percentage of the 25 denoising steps in which each stream reuses its cache (mean over 100 cases); the second row gives the percentage of tokens removed by token reduction when each stream is computed. Dashed grey marks naive whole-sequence caching (first row) and an equal split of total token reduction (second row).
    \label{fig:policy-streams}
\end{figure*}

The searched policies exploit the asymmetry of source and target tokens across all three editors (\cref{fig:policy-streams}). They reuse the source stream for more denoising steps in most settings, with a few exceptions for VideoCoF at $5\times$ and $10\times$ acceleration. Token reduction likewise concentrates on the source. ReCo removes at most 23\% of target tokens and always removes a smaller fraction from the target than from the source. Bernini-R and VideoCoF keep all target tokens, and several VideoCoF policies disable token reduction altogether.

\begin{figure*}[t]
  \centering
  \includegraphics[width=\textwidth]{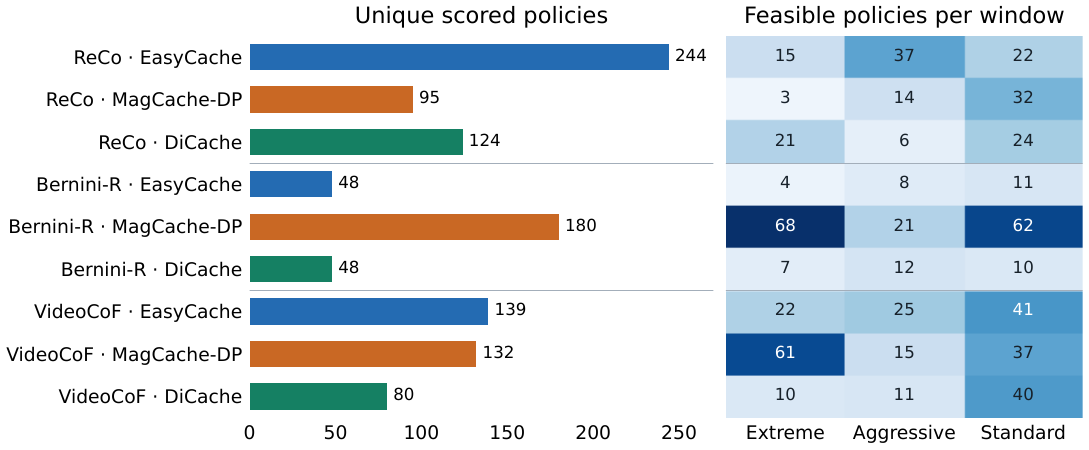}
  \caption{BPS covers all three compute windows for every combination of video editing model and base caching method. The bars count unique policies with a valid calibration VQA score. The table on the right counts scored policies within each compute window.}
  \label{fig:bps-window-coverage}
\end{figure*}

\paragraph{Budget coverage.}
BPS finds multiple feasible policies in every analysis window for all nine editor--cache pairs, including the tightest budgets (\cref{fig:bps-window-coverage}). The three windows are $C\in[0.075,0.125]$ (extreme), $[0.17,0.23]$ (aggressive), and $[0.25,0.38]$ (standard). A policy is feasible when its measured $C$ falls within the window and a valid calibration VQA score is available. As illustrated, the number of unique and feasible policies varies across different combinations, reflecting differences in the size and distribution of their search spaces.

\begin{table*}[t]
  \centering
  \small
  \setlength{\tabcolsep}{3pt}
  \caption{\textbf{Combining caching and token reduction boosts VQA while cutting FLOPs across all three caching families.} Ablations of caching and token reduction (TR) near $C=0.2$. A checkmark indicates an enabled component and a dash indicates a disabled component. BPS and semantic roles are enabled throughout.}
  \label{tab:ablation-components}
  \resizebox{\textwidth}{!}{%
    \begin{tabular}{cc ccccc ccccc ccccc}
\toprule
\multirow{2}{*}{Caching} & \multirow{2}{*}{TR} & \multicolumn{5}{c}{EasyCache} & \multicolumn{5}{c}{MagCache} & \multicolumn{5}{c}{DiCache} \\
\cmidrule(lr){3-7}
\cmidrule(lr){8-12}
\cmidrule(lr){13-17}
 &  & $C\downarrow$ & Speedup$\uparrow$ & VQA$\uparrow$ & DOVER$\uparrow$ & LPIPS$\downarrow$ & $C\downarrow$ & Speedup$\uparrow$ & VQA$\uparrow$ & DOVER$\uparrow$ & LPIPS$\downarrow$ & $C\downarrow$ & Speedup$\uparrow$ & VQA$\uparrow$ & DOVER$\uparrow$ & LPIPS$\downarrow$ \\
\midrule
$\checkmark$ & -- & 0.204 & $4.89\times$ & 6.25 & \textbf{0.538} & \textbf{0.217} & 0.183 & $5.47\times$ & 4.20 & 0.452 & 0.361 & 0.202 & $4.96\times$ & 5.15 & 0.500 & 0.277 \\
-- & $\checkmark$ & 0.243 & $4.12\times$ & 1.75 & 0.116 & 0.730 & 0.243 & $4.12\times$ & 1.75 & 0.116 & 0.730 & 0.243 & $4.12\times$ & 1.75 & 0.116 & 0.730 \\
\rowcolor{cvprblue!8} $\checkmark$ & $\checkmark$ & 0.188 & $5.31\times$ & \textbf{6.40} & 0.524 & 0.221 & 0.176 & $5.69\times$ & \textbf{5.90} & \textbf{0.491} & \textbf{0.256} & 0.188 & $5.33\times$ & \textbf{5.25} & \textbf{0.507} & \textbf{0.251} \\
\bottomrule
\end{tabular}}%
\end{table*}

\section{Ablations}
\label{sec:suppl-ablation}

\Cref{tab:ablation-components} compares the full method with caching-only and token-reduction-only variants on ReCo across EasyCache, MagCache, and DiCache, with BPS and role-aware controls enabled throughout. Combining caching and token reduction improves VQA while reducing FLOPs relative to caching alone in all three families. MagCache gains the most in VQA, rising from 4.20 to 5.90 as $C$ falls from 0.183 to 0.176, with gains in DOVER and LPIPS as well. With EasyCache, the full method improves overall evaluation metrics, namely on VQA and FLOPs speedup. Caching is central to preserving quality under aggressive acceleration, as token reduction alone achieves only 1.75 VQA despite using more FLOPs than the full method.

\section{Implementation details}
\label{sec:suppl-implementation}

\subsection{Evaluation setup}
\label{sec:suppl-evaluation}
\paragraph{Dataset and hardware.}
In addition to 100 random videos in ReCo-Bench, we also test on another 50 random videos from OpenVE-Bench. The ablation on caching, token-reduction, and their composition in \cref{sec:suppl-ablation} use 20 cases each, with five per editing task. All experiments are mainly run on B300 GPU, with one per run. Most experiments use 25 denoising steps. 

\paragraph{Evaluation Metrics.}
We evaluate editing quality using DOVER, VQA, PSNR, and SSIM. DOVER measures perceptual video quality. In this supplementary material, PSNR and SSIM are used to measure reconstruction fidelity using the vanilla output from the same editor as the reference.

In addition to these metrics, VQA measures semantic and editing fidelity using a vision-language-model judge. The judge is given the source frame, the corresponding vanilla and accelerated outputs, and the editing instruction, and assigns a score from 1 to 10. We use Qwen3.8-27B with a single 480p frame for evaluation. 

\subsection{Role-aware caching}
\label{sec:suppl-stream-caching}

\paragraph{Adaptive reuse decisions in EasyCache and DiCache.}
Each stream maintains its own drift accumulator. EasyCache updates the stream's input--output transformation rate at recomputed steps and uses it to predict relative output change from subsequent input changes.
DiCache measures the relative L1 change in shallow probe outputs for each stream and uses the accumulated change to decide when to reuse that stream's features.
Note that in addition to these drift functions, warmup steps and reuse limits can force recomputation.

\begin{figure*}[t]
    \centering
    \resizebox{\textwidth}{!}{\begingroup
\pgfplotsset{
  colormap={reuseerror}{
    rgb255=(0,0,0)
    rgb255=(90,0,0)
    rgb255=(200,0,0)
    rgb255=(255,100,0)
    rgb255=(255,200,0)
    rgb255=(255,255,220)
  }
}
\definecolor{dpcompute}{HTML}{3B4658}
\newcommand{\dpPitch}{0.56}
\newcommand{\dpW}{0.47}
\newcommand{\dpH}{0.43}
\newcommand{\DPColor}[1]{%
  \pgfmathsetmacro{\dpvalue}{max(0,min(1,ln(#1/0.00035183)/ln(1.4755753/0.00035183)))}%
  \pgfplotscolormapaccess[0:1]{\dpvalue}{reuseerror}%
  \edef\dptmp{\noexpand\definecolor{dpskip}{rgb}{\pgfmathresult}}\dptmp%
}
\newcommand{\DPCompute}[3]{%
  \pgfmathsetmacro{\dpx}{#1*\dpPitch+#3*(\dpW/2)}%
  \path[fill=dpcompute,draw=none]
    (\dpx,#2) rectangle ++(\dpW/2,\dpH);%
}
\newcommand{\DPSkip}[5]{%
  \DPColor{#4}%
  \pgfmathsetmacro{\dpx}{#1*\dpPitch+#3*(\dpW/2)}%
  \path[fill=dpskip,draw=none]
    (\dpx,#2) rectangle ++(\dpW/2,\dpH);%
  \node[font=\tiny,text=white]
    at ({\dpx+\dpW/4},{#2+\dpH/2}) {#5};%
}
\newcommand{\DPBothCompute}[2]{\DPCompute{#1}{#2}{0}\DPCompute{#1}{#2}{1}}
\newcommand{\DPBothSkip}[5]{\DPSkip{#1}{#2}{0}{#3}{#5}\DPSkip{#1}{#2}{1}{#4}{#5}}
\newcommand{\DPWholeCompute}[2]{%
  \pgfmathsetmacro{\dpx}{#1*\dpPitch}%
  \path[fill=dpcompute,draw=none] (\dpx,#2) rectangle ++(\dpW,\dpH);%
}
\newcommand{\DPWholeSkip}[4]{%
  \DPColor{#3}%
  \pgfmathsetmacro{\dpx}{#1*\dpPitch}%
  \path[fill=dpskip,draw=none] (\dpx,#2) rectangle ++(\dpW,\dpH);%
  \node[font=\tiny,text=white]
    at ({\dpx+\dpW/2},{#2+\dpH/2}) {#4};%
}

\begin{tikzpicture}[x=1cm,y=1cm]
  \foreach \t in {0,...,4,10,15,19,22,24}{\DPWholeCompute{\t}{0}}
  \DPWholeSkip{5}{0}{0.000920}{1}
  \DPWholeSkip{6}{0}{0.002611}{2}
  \DPWholeSkip{7}{0}{0.004676}{3}
  \DPWholeSkip{8}{0}{0.007974}{4}
  \DPWholeSkip{9}{0}{0.010936}{5}
  \DPWholeSkip{11}{0}{0.000694}{1}
  \DPWholeSkip{12}{0}{0.002305}{2}
  \DPWholeSkip{13}{0}{0.005692}{3}
  \DPWholeSkip{14}{0}{0.009945}{4}
  \DPWholeSkip{16}{0}{0.001188}{1}
  \DPWholeSkip{17}{0}{0.005261}{2}
  \DPWholeSkip{18}{0}{0.014690}{3}
  \DPWholeSkip{20}{0}{0.005115}{1}
  \DPWholeSkip{21}{0}{0.027565}{2}
  \DPWholeSkip{23}{0}{0.034106}{1}

  \foreach \t in {0,...,3,19,24}{\DPBothCompute{\t}{0.72}}
  \DPBothSkip{4}{0.72}{0.000518}{0.001902}{1}
  \DPBothSkip{5}{0.72}{0.001610}{0.005220}{2}
  \DPBothSkip{6}{0.72}{0.003288}{0.009097}{3}
  \DPSkip{7}{0.72}{0}{0.005377}{4}\DPCompute{7}{0.72}{1}
  \DPSkip{8}{0.72}{0}{0.008287}{5}\DPSkip{8}{0.72}{1}{0.000784}{1}
  \DPCompute{9}{0.72}{0}\DPSkip{9}{0.72}{1}{0.002326}{2}
  \DPSkip{10}{0.72}{0}{0.000372}{1}\DPSkip{10}{0.72}{1}{0.005052}{3}
  \DPSkip{11}{0.72}{0}{0.001516}{2}\DPSkip{11}{0.72}{1}{0.009457}{4}
  \DPSkip{12}{0.72}{0}{0.003415}{3}\DPCompute{12}{0.72}{1}
  \DPSkip{13}{0.72}{0}{0.006883}{4}\DPSkip{13}{0.72}{1}{0.001011}{1}
  \DPSkip{14}{0.72}{0}{0.010938}{5}\DPSkip{14}{0.72}{1}{0.003429}{2}
  \DPCompute{15}{0.72}{0}\DPSkip{15}{0.72}{1}{0.009149}{3}
  \DPSkip{16}{0.72}{0}{0.000900}{1}\DPCompute{16}{0.72}{1}
  \DPSkip{17}{0.72}{0}{0.003999}{2}\DPSkip{17}{0.72}{1}{0.001918}{1}
  \DPSkip{18}{0.72}{0}{0.011241}{3}\DPSkip{18}{0.72}{1}{0.009270}{2}
  \DPSkip{20}{0.72}{0}{0.003976}{1}\DPSkip{20}{0.72}{1}{0.006253}{1}
  \DPSkip{21}{0.72}{0}{0.020870}{2}\DPCompute{21}{0.72}{1}
  \DPCompute{22}{0.72}{0}\DPSkip{22}{0.72}{1}{0.019411}{1}
  \DPSkip{23}{0.72}{0}{0.023549}{1}\DPCompute{23}{0.72}{1}

  \foreach \y in {0,0.72}{
    \foreach \t in {0,...,24}{
      \pgfmathsetmacro{\dpx}{\t*\dpPitch}
      \path[draw=black,fill=none,line width=0.35pt]
        (\dpx,\y) rectangle ++(\dpW,\dpH);
    }
  }
  \foreach \t in {0,...,24}{
    \pgfmathsetmacro{\dpx}{\t*\dpPitch}
    \draw[white,line width=0.16pt]
      ({\dpx+\dpW/2},0.72) -- ++(0,\dpH);
  }

  \foreach \t in {0,...,24}{
    \node[font=\tiny,anchor=north]
      at ({\t*\dpPitch+\dpW/2},-0.06) {\t};
  }
  \node[font=\scriptsize,anchor=north] at ({12*\dpPitch+\dpW/2},-0.30)
    {denoising step $t$};

  \pgfmathsetmacro{\barx}{24*\dpPitch+\dpW+0.20}
  \foreach \i in {0,...,39}{
    \pgfmathsetmacro{\v}{\i/39}
    \pgfplotscolormapaccess[0:1]{\v}{reuseerror}
    \edef\dptmp{\noexpand\definecolor{dpbar}{rgb}{\pgfmathresult}}\dptmp
    \path[fill=dpbar,draw=none] (\barx,{0.02+1.14*\i/40})
      rectangle ++(0.15,{1.14/40+0.002});
  }
  \draw[black,line width=0.25pt] (\barx,0.02) rectangle ++(0.15,1.14);
  \node[font=\tiny,anchor=south]
    at ({\barx+0.075},1.20) {reuse error};
  \foreach \value/\lab in {0.001/$10^{-3}$,0.01/$10^{-2}$,0.1/$10^{-1}$,1/$10^{0}$}{
    \pgfmathsetmacro{\yy}{0.02+1.14*ln(\value/0.00035183)/ln(1.4755753/0.00035183)}
    \draw (\barx+0.15,\yy) -- ++(0.04,0);
    \node[font=\tiny,anchor=west]
      at ({\barx+0.22},\yy) {\lab};
  }
\end{tikzpicture}
\endgroup}
    \caption{\textbf{Role-specific DP scheduling lowers calibrated reuse error at the same stream-evaluation budget.} \emph{Top:} each denoising step has separate source (left half) and target (right half) decisions. \emph{Bottom:} greedy whole-sequence MagCache shares a decision. Gray cells indicate recomputation; coloured cells encode calibrated reuse error, with numbers indicating consecutive reused steps. For the illustrated schedules, summed calibrated proxy error decreases from $0.267$ to $0.191$.}
    \label{fig:dp-schedule}
\end{figure*}
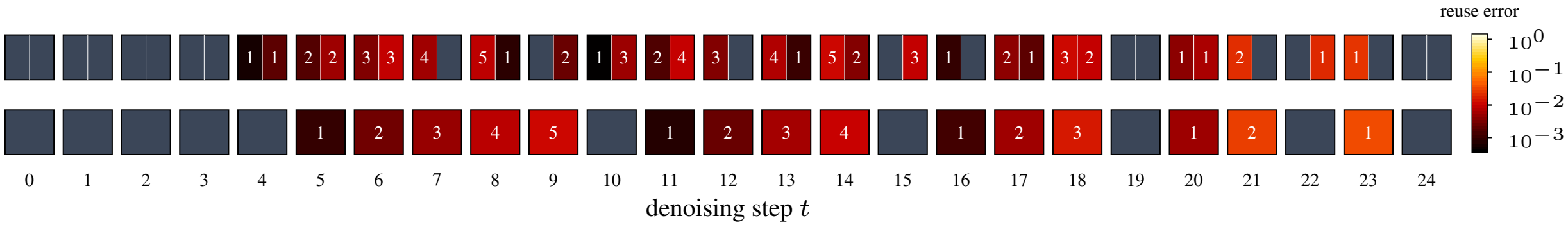

\paragraph{MagCache calibration and scheduling.}
Original MagCache uses calibrated ratios of consecutive residual norms and an error threshold to decide when to recompute. For a given compute budget, our scheduler uses dynamic programming to choose where to skip so as to minimize estimated reuse error, with separate schedules for the source and target streams.
For each editor, we run vanilla inference on calibration clips. We record $F_{t,c,b}^{r}$, the transformer backbone's output minus its input for stream $r$, at step $t$ on clip $c$ in the conditional or unconditional guidance pass $b$. We estimate the cost $D_r(k,t)$ of reusing a residual from $k$ steps earlier by averaging the relative squared change over clips and guidance passes.
\begin{equation}
  D_r(k,t)=\mathbb{E}_{c,b}\!\left[
    \frac{\left\lVert F_{t,c,b}^{r}-F_{t-k,c,b}^{r}\right\rVert_2^2}
         {\left\lVert F_{t,c,b}^{r}\right\rVert_2^2}
  \right].
  \label{eq:stream-aware-cost}
\end{equation}
Let $C_r(j,e)$ be the minimum reuse cost through denoising step $e$, given that stream $r$ has been computed exactly $j$ times by that point, including at step $e$. If $s$ is the last computed step before $e$, steps $s+1$ through $e-1$ reuse the residual cached at $s$. At step $e$, the stream is recomputed. We define:
\begin{equation}
  C_r(j,e)=\min_{s<e}\Bigl[C_r(j-1,s)+w_r\sum_{t=s+1}^{e-1}D_r(t-s,t)\Bigr],
  \label{eq:offline-dp-scheduler}
\end{equation}
where $w_r$ is a positive error weight set to $1$ in our experiments. Every schedule computes step $0$, so $C_r(1,0)=0$ and other initial states are infeasible. Policy search limits consecutive skips and specifies how many of the first and last steps must be computed. The scheduler considers only choices that satisfy these limits. Over $T$ denoising steps, the total cost $E_r(j)$ also includes reuse after the last computed step $e$.
\begin{equation}
  E_r(j)=\min_e\left[
    C_r(j,e)+w_r\sum_{t=e+1}^{T-1}D_r(t-e,t)
  \right].
  \label{eq:suppl-dp-terminal-cost}
\end{equation}
Policy search chooses the total number of skips $B_{\rm skip}$ across both streams and the fraction $\rho\in[0,1]$ to assign to the target. This gives the requested skip counts
\begin{equation}
  n_{tgt}=\operatorname{round}(\rho B_{\rm skip}),\qquad
  n_{src}=B_{\rm skip}-n_{tgt}.
  \label{eq:suppl-dp-stream-allocation}
\end{equation}
If the scheduling constraints allow fewer skips than requested for one stream, the scheduler moves the remaining skips to the other stream. For example, if the target stream is assigned six skips and can skip at most four steps, the scheduler gives the source stream two more skips if its constraints allow.
In \cref{fig:dp-schedule}, both schedules perform 20 of the 50 possible stream computations across 25 denoising steps. With 16 source skips and 14 target skips, our schedule reduces estimated reuse error from $0.267$ for greedy MagCache to $0.191$ (about 28\%).

\subsection{Budget-aware policy search}
\label{sec:suppl-policy-search}
\Cref{alg:budget-search} implements the budget-aware policy search introduced in the main paper. We first evaluate a set of candidate policies on calibration clips and record their relative FLOPs and VQA. In later generations, we combine and modify existing policies to propose new ones. We use FLOPs and VQA to select the next population from the existing and new policies, while keeping every evaluated policy in an archive. After the main search, we explore additional candidates near the center of each empty budget window. We return the highest-VQA policy in each populated window and report any windows that remain empty.

\begin{algorithm}[t]
  \caption{Budget-aware policy search}
  \label{alg:budget-search}
  \small
  \begin{algorithmic}[1]
    \Require Calibration videos $\mathcal D_{\rm cal}$
    \Require Budget windows $\{W_j\}_{j=1}^{K}$
    \Require Population size $N$, generations $G$, window quota $q$ ($0$ when disabled)
    \Ensure Selected policies for populated windows; report unfilled windows
    \State Initialize population $P$ with $N$ policies
    \State Evaluate $P$ on $\mathcal D_{\rm cal}$; archive $A\gets P$
    \For{$g=2,\ldots,G$}
      \State $Q\gets\varnothing$
      \While{$|Q|<N$}
        \State $\phi_a,\phi_b\gets\Call{SelectParents}{P}$
        \State $\phi_c,\phi_d\gets\Call{Crossover}{\phi_a,\phi_b}$
        \State $\phi_c\gets\Call{Mutate}{\phi_c}$; $\phi_d\gets\Call{Mutate}{\phi_d}$
        \If{$\phi_c\notin A\cup Q$} \State Add $\phi_c$ to $Q$ \EndIf
        \If{$|Q|<N$ and $\phi_d\notin A\cup Q$} \State Add $\phi_d$ to $Q$ \EndIf
      \EndWhile
      \State Evaluate new policies in $Q$; $A\gets A\cup Q$
      \State $P\gets\Call{Select}{P\cup Q,q}$
    \EndFor
    \For{$j=1,\ldots,K$}
      \Comment{Refine an empty budget window}
      \If{no policy in $A$ has $C(\phi)\in W_j$}
        \State $A\gets A\cup\Call{SearchNear}{b_j}$
      \EndIf
      \If{a policy in $A$ has $C(\phi)\in W_j$}
        \State $\phi_j\gets\arg\max_{\phi\in A,\,C(\phi)\in W_j}v(\phi)$
      \Else
        \State Report window $W_j$ as unfilled
      \EndIf
    \EndFor
    \State \Return Selected policies and unfilled-window status
  \end{algorithmic}
\end{algorithm}

\paragraph{Population initialization.}
We initialize the population with random policies and seeds whose estimated FLOPs are close to the target compute budgets. For a candidate policy $\phi$ using caching method $m$, we estimate relative denoiser FLOPs as
\begin{equation}
\widehat C_m(\phi)=\widehat r_{\mathrm{cache},m}(\phi)\,
\widehat r_{\mathrm{TR}}(\phi)+\widehat C_{\mathrm{overhead},m}(\phi).
\label{eq:initial-compute-approx}
\end{equation}
For EasyCache, we estimate recomputations from reuse thresholds, mandatory steps, and limits on consecutive skips. For DiCache, we apply the reuse rule to recorded probe measurements to estimate recomputations. For MagCache, we sum the modeled FLOPs of the scheduled steps, accounting for which streams are recomputed at each step, and divide by vanilla FLOPs.

The token-reduction factor $\widehat r_{\mathrm{TR}}(\phi)$ estimates the fraction of compute that remains after applying the policy's drop settings, with a separate fit for each editor. The overhead term $\widehat C_{\mathrm{overhead},m}(\phi)$ estimates additional work as a fraction of vanilla denoiser FLOPs. For DiCache, this term accounts for the shallow probes, based on their depth and predicted number of calls. The seed estimates set this term to zero for EasyCache and MagCache. We use $\widehat C_m$ to choose seeds and compute the reported $C$ from execution statistics.

\begin{table}[t]
  \centering
  \small
  \setlength{\tabcolsep}{2.2pt}
  \caption{Cost of the original role-aware policy searches, including continuations and refinements. $N$ is the population per generation in the main search. Scored policies are counted once across budget windows. The table uses four videos per policy.}
  \label{tab:policy-search-cost}
  \begin{tabular}{@{}llrrrr@{}}
    \toprule
    Editor & Cache & $N$ & \shortstack[r]{Policies} & \#videos / policy & \#videos \\
    \midrule
    ReCo & EasyCache   & 20 & 244 & 4 & 976 \\
         & MagCache    & 12 & 95  & 4 & 380 \\
         & DiCache     & 16 & 124 & 4 & 496 \\
    \midrule
    Bernini-R & EasyCache   & 12 & 48  & 4 & 192 \\
              & MagCache    & 12 & 180 & 4 & 720 \\
              & DiCache     & 12 & 48  & 4 & 192 \\
    \midrule
    VideoCoF & EasyCache   & 12 & 139 & 4 & 556 \\
             & MagCache    & 12 & 132 & 4 & 528 \\
             & DiCache     & 12 & 80  & 4 & 320 \\
    \bottomrule
  \end{tabular}
\end{table}

\paragraph{Calibration cost.}
A fresh search with $M$ policies per generation and $G$ generations including initialization budgets $MG|\mathcal D_{\rm cal}|$ videos, one per policy and calibration video. The original searches used 4 ReCo-Bench videos.

\paragraph{Library operators.}
We use NSGA-II from pymoo~\cite{pymoo} with objectives $(C,-v)$. Binary parent tournaments compare dominance, then crowding distance, breaking remaining ties randomly. Simulated binary crossover uses pair probability $0.9$, per-variable probability $0.5$, and distribution index $\eta_c=15$. Polynomial mutation uses offspring probability $0.9$, conditional per-variable probability $1/n$ for $n$ free variables, and index $\eta_m=20$. Operators respect parameter bounds; integer values are rounded, tied settings restored, and duplicate offspring removed.

\paragraph{Budget-window survival.}
When the window quota is enabled, we keep up to $q$ of the highest-VQA candidates in each populated window, within the population limit $N$. We fill the remaining slots in order of non-dominated rank on $(C,-v)$. If only some candidates of the same rank can fit, we give priority to the candidate with the lowest FLOPs and the candidate with the highest VQA. We fill any remaining slots using crowding distance, which favors candidates with larger gaps to their neighbors after scaling FLOPs and VQA to the same range. \Cref{sec:suppl-bps-diagnostics} gives the settings used for each editor.

\paragraph{Additional search for empty windows.}
An empty window receives a genetic search with 12 candidates for three generations, initialized from the ten evaluated policies nearest $b_j$ and two budget-guided seeds.
Its objective is
\begin{equation}
v(\phi)-\lambda\max(0,C(\phi)-b_j-\epsilon_j),\qquad\lambda=50.
\label{eq:suppl-window-search-objective}
\end{equation}
This penalizes compute above the window's upper bound.
The resulting candidates are added to the archive.

\subsection{Policy search diagnostics}
\label{sec:suppl-bps-diagnostics}

\paragraph{Generations and search settings.}
For ReCo, EasyCache used $N=20$ for eight generations plus a four-generation continuation; DiCache used $N=16$ for one scored generation plus a five-generation continuation; and MagCache used $(N,G)=(12,4)$. Bernini-R used $N=12$ with four generations for EasyCache and DiCache and six for MagCache, while VideoCoF used $N=12$ for five generations. Generation counts include the initial population. All three editors used non-dominated rank and crowding distance to select survivors. The ReCo EasyCache and DiCache continuations applied this ranking within broad FLOPs buckets to spread candidates across budgets. For Bernini-R and VideoCoF, we first kept up to three of the highest-VQA candidates in each window, then filled the remaining slots using rank and crowding.

\begin{table}[t]
  \centering
  \small
  \setlength{\tabcolsep}{4pt}
  \caption{Median execution and VQA evaluation times per policy, and total search wall time. This search is a one-time cost, as the resulting policies can be directly reused at inference time.}
  \label{tab:bps-runtime}
  \resizebox{\columnwidth}{!}{%
    \begin{tabular}{@{}llrrr@{}}
      \toprule
      Editor & Cache & \shortstack[r]{Execution\\(min / policy)} & \shortstack[r]{VQA eval\\(min / policy)} & \shortstack[r]{Total search\\(h)} \\
      \midrule
      ReCo      & EasyCache     & 10.2 & 0.32 & 18.1 \\
                & MagCache & 11.6 & 0.34 & 20.8 \\
                & DiCache       &  9.4 & 0.33 & 12.3 \\
      \midrule
      Bernini-R & EasyCache     &  9.1 & 0.43 &  5.1 \\
                & MagCache &  8.2 & 0.54 & 17.9 \\
                & DiCache       &  8.0 & 0.56 &  6.0 \\
      \midrule
      VideoCoF  & EasyCache     &  5.2 & 0.46 & 13.0 \\
                & MagCache &  4.5 & 0.34 & 10.8 \\
                & DiCache       &  5.3 & 0.41 &  9.5 \\
      \bottomrule
    \end{tabular}%
  }
\end{table}

\paragraph{Calibration evaluation runtime.}
\Cref{tab:bps-runtime} shows that policy execution dominates evaluation cost, requiring $4.5$--$11.6$ minutes per policy, while VQA scoring adds only $0.32$--$0.56$ minutes. Across all editor--cache pairs, the complete BPS search finishes within $5.1$--$20.8$ hours of wall-clock time, with parallel candidate execution and batched VQA evaluation keeping the overall search cost practical. Importantly, this is one-time cost per editor and caching family, and the resulting policies can be reused at inference time.

\end{document}